\documentclass[10pt,twocolumn,letterpaper]{article}

\usepackage[pagenumbers]{paperlayout} %
\usepackage{xcolor}

\usepackage{cuted} %

\usepackage{currfile} %

\usepackage{caption} %

\definecolor{linkblue}{rgb}{0.21,0.49,0.74}
\usepackage[pagebackref,breaklinks,colorlinks,allcolors=linkblue]{hyperref}
\usepackage{multirow}
\usepackage{xcolor}

\usepackage{colortbl}
\definecolor{bestcell}{HTML}{DDF2E1}
\definecolor{secondcell}{HTML}{E1ECF8}  %
\newcommand{\best}[1]{\cellcolor{bestcell}\textbf{#1}}
\newcommand{\second}[1]{\cellcolor{secondcell}\underline{#1}}

\title{Control Delayed, Not Denied: Low-Latency Video World Models with Speculative Camera Conditioning and Late-Arrival Correction}

\author{
{\normalsize Haolin Lu$^{1,2}$ \hspace{0.75em}%
Yanni Zhang$^{2}$ \hspace{0.75em}%
Jinxu Xiang$^{2}$ \hspace{0.75em}%
Hanlei Guo$^{2}$ \hspace{0.75em}%
Haodong Li$^{1}$ \hspace{0.75em}%
Alan Zhao$^{2}$, \hspace{0.75em}%
Ran Zhang$^{2}$}
\\[2pt]
$^{1}$University of California \qquad
$^{2}$Tencent
\\[5pt]
{\tt\small
hall128@ucsd.edu, \{yanniizhang, hannahlguo, jinxuxiang\}@tencent.com,
}
\\[-1pt]
{\tt\small
hal211@ucsd.edu, alantzhao@tencent.com, ranorizhang@global.tencent.com
}
}

\begin{document}
\maketitle

\begin{strip}
\centering
\includegraphics[width=\linewidth]{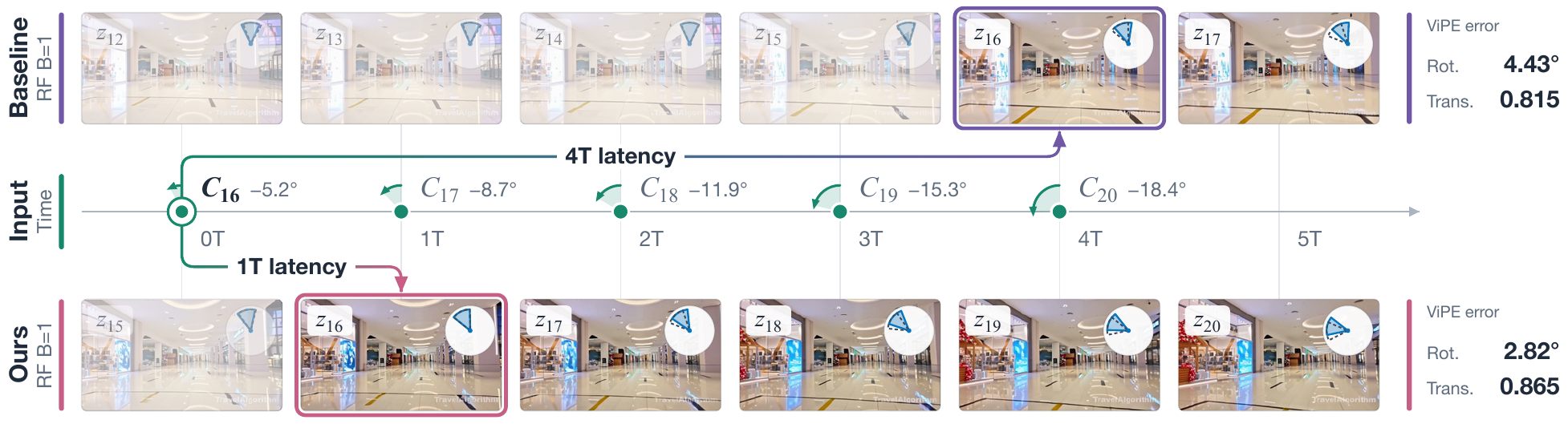}
\captionsetup{hypcap=false}
\captionof{figure}{
\textbf{Low-latency camera control in video world models.}
We illustrate the latency between receiving a camera input and producing its corresponding latent frame. 
Camera poses \textcolor[HTML]{17886C}{\textbf{$C_i$}} arrive every $T$, following a left-turn trajectory starting at $C_{16}$, with yaw angles indicated by the arcs. Both visualized methods use Rolling Forcing (RF)~\cite{liu2025rolling} with one latent per block. The \textcolor[HTML]{7058A7}{\textbf{baseline}} (top) waits for actual camera inputs before denoising, producing $z_{16}$ after approximately $4T$. In contrast, \textcolor[HTML]{C75E85}{\textbf{ours}} (bottom) starts denoising $z_{16}$ with predicted poses and use $C_{16}$ only at the final step for correction, theoretically reducing latency to about $T$ with comparable visual quality and camera trajectory accuracy. Compasses compare input yaw (dashed) with ViPE-estimated yaw~\cite{huang2025vipe} (filled blue), with rotations exaggerated by $5\times$ for clarity.
}
\captionsetup{hypcap=true}
\label{fig:\currfilebase}%
\end{strip}

\begin{abstract}
Recent video world models can generate realistic videos at real-time frame rates. However, high throughput does not necessarily mean low response latency. We reveal that existing generation pipelines introduce substantial input-waiting latency beyond the cost of denoising itself. To address this, we propose a latency-hiding approach that begins denoising with predicted camera controls and corrects intermediate latents as actual inputs arrive. Specifically, we combine infinite-homography warping with modified DMD post-training to enable joint camera correction and denoising. Our method integrates with both Self-Forcing and Rolling-Forcing, achieving $1.65\times$ and $6.01\times$ input-to-latent latency speedups on an 
single
GPU, respectively, with only $5.6\%$ and $4.9\%$ lower FPS while maintaining comparable camera accuracy and visual quality.
\end{abstract}

\begin{figure}
    \centering
    \includegraphics[width=\linewidth]{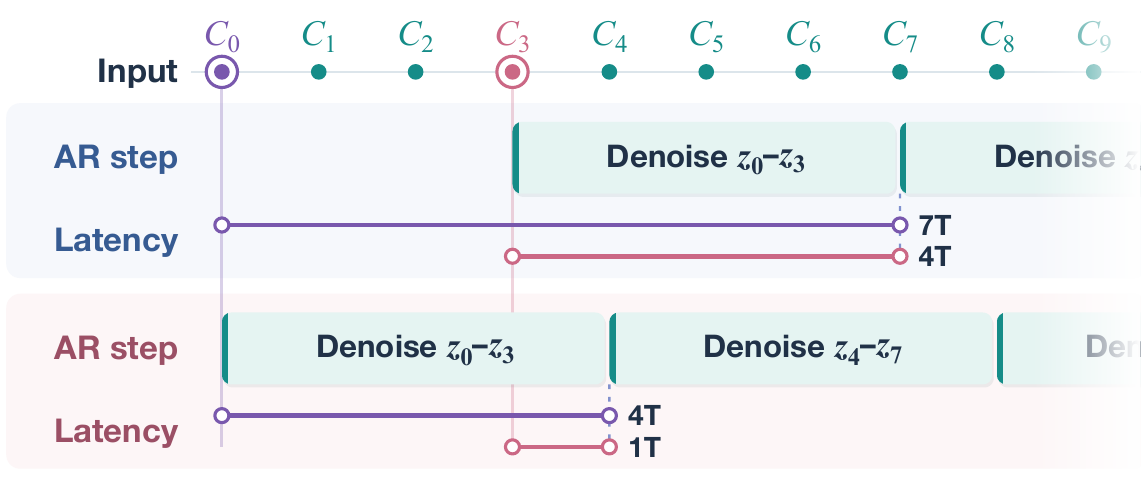}
    \caption{\textbf{The latency cost of waiting for inputs.}
Consider back-to-back \colorbox[HTML]{E8F4F2}{autoregressive (AR) generation blocks}, each taking $4T$ to generate four latent frames. If camera inputs arrive at regular intervals and each block waits for all four inputs before starting, the resulting timeline is shown in the \textit{\textcolor[HTML]{3F5A8E}{\textbf{blue panel}}}. The first input of each block ($C_0, C_4, \dots$) therefore has a total latency of $7T$, since generation must wait an additional $3T$ for the remaining inputs to arrive. If generation instead can start as soon as the first input arrived, the latency would drop to $4T$, as shown in the \textit{\textcolor[HTML]{915365}{\textbf{pink panel}}}.
}
    \label{fig:input-generation-layout}
\end{figure}

\section{Introduction}

Recent video world models~\cite{wang2026matrix,lingbot-world-v2,huang2026solarwmopendatascalable,sun2025worldplay,hyworld2026} can generate realistic, controllable videos at real-time frame rates. However, high frames per second (FPS) does not always mean fast response to user inputs. Many models generate a batch of frames together for better efficiency, but this increases latency in two ways: waiting longer for all inputs to arrive and taking longer to generate each block. In this work, we reduce this waiting time by starting generation early with speculative camera poses and correcting the partially denoised latents when the actual poses arrive. This allows generation to proceed while waiting for incoming inputs, reducing latency with little additional computation. 
We implement our approach on SolarWM~\cite{huang2026solarwmopendatascalable} WAN2.2-5B~\cite{wan2025}. Experiments across diverse scenes demonstrate $1.65\times$ and $6.01\times$ latency speedups for Self-Forcing~\cite{huang2025selfforcing} and Rolling-Forcing~\cite{liu2025rolling}, respectively, while maintaining comparable throughput, camera trajectory accuracy, and visual quality.

Input-to-frame latency consists of three components: (1) waiting for inputs, (2) denoising latents, and (3) decoding latents into pixel frames. In this work, we focus on the first two, which we call \emph{input-to-latent latency}, leaving VAE decoding, which can be pipelined~\cite{choi2026speculative,wang2025pipeditacceleratingdiffusiontransformers} or accelerated~\cite{BoerBohan2025TAEHV,kang2026flashdecoder}, outside the scope. \Cref{fig:input-generation-layout} illustrates how input waiting alone can add substantial latency. For a block generating $N$ latent frames in $NT$, with camera inputs arriving every $T$, the first input must wait $(N-1)T$ before generation begins. Starting generation immediately would eliminate this delay, reducing its total latency to $NT$.

\begin{figure}
    \centering
    \includegraphics[width=\linewidth]{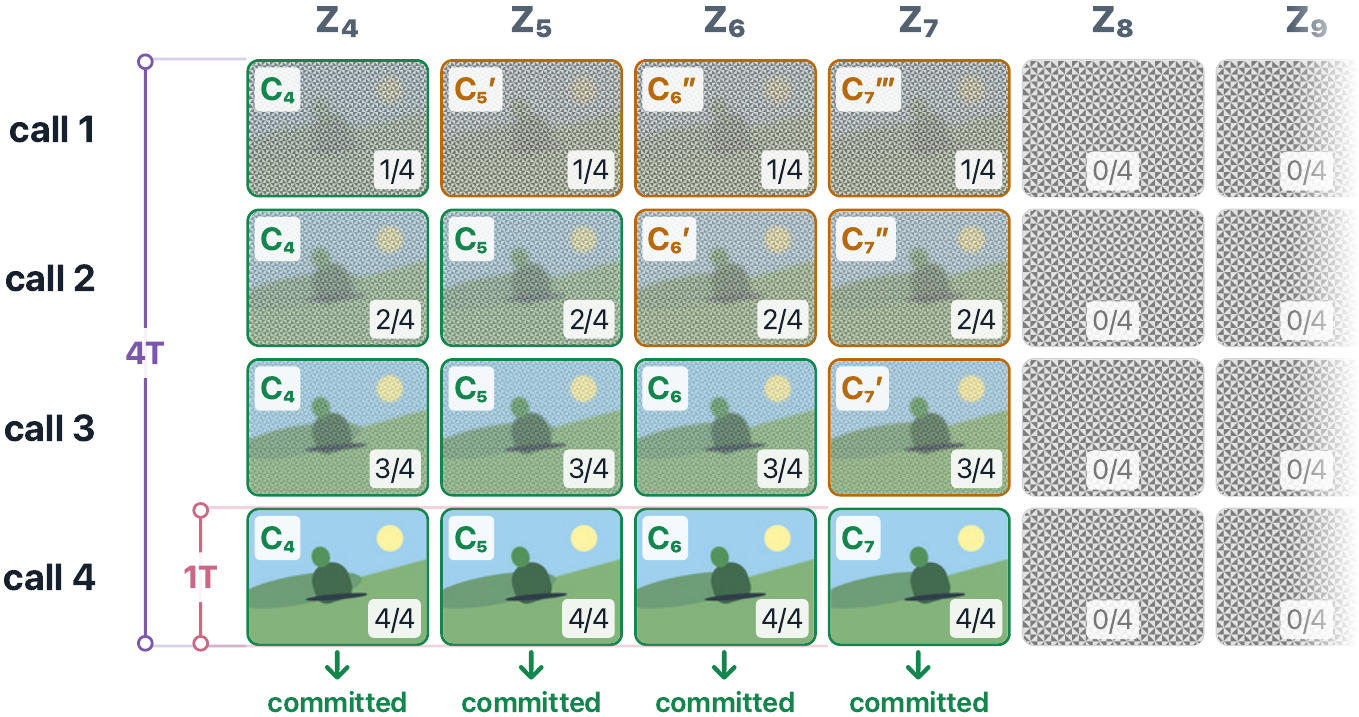}
    \caption{
    \textbf{Late-arriving camera inputs in Self Forcing (SF).}
The horizontal axis shows latent frames, and the vertical axis shows denoising steps. Here, SF jointly denoises four latents in four steps, with all latents sharing the same noise level at each step. Following the timing in the \textcolor[HTML]{915365}{\textbf{pink panel}} of \cref{fig:input-generation-layout}, only the first ground-truth (GT) camera pose $C_4$ is available at step~1, with one new GT pose arriving after each step. Missing inputs are filled with speculative poses ($C_i'$, $C_i''$, or $C_i'''$) until their GT poses arrive. The first latent in each block, $C_4$ here, still has the longest latency of $4T$.
}
    \label{fig:late-arrival-in-selfforcing}
\end{figure}

To achieve this, we start denoising immediately with predicted future camera poses and correct partially denoised latents as ground-truth (GT) poses arrive. The key observation is that even distilled models~\cite{yin2024one,yin2024improved} typically require multiple denoising steps per block (often four), allowing new camera inputs to be incorporated in later steps, as illustrated in \cref{fig:late-arrival-in-selfforcing}. We ensure that each latent is conditioned on its GT pose at least once before being committed, allowing it to be corrected. However, the first latent still incurs a latency of $NT$, which determines the overall response latency since frames must be presented at a uniform rate.

\begin{figure}
    \centering
    \includegraphics[width=\linewidth]{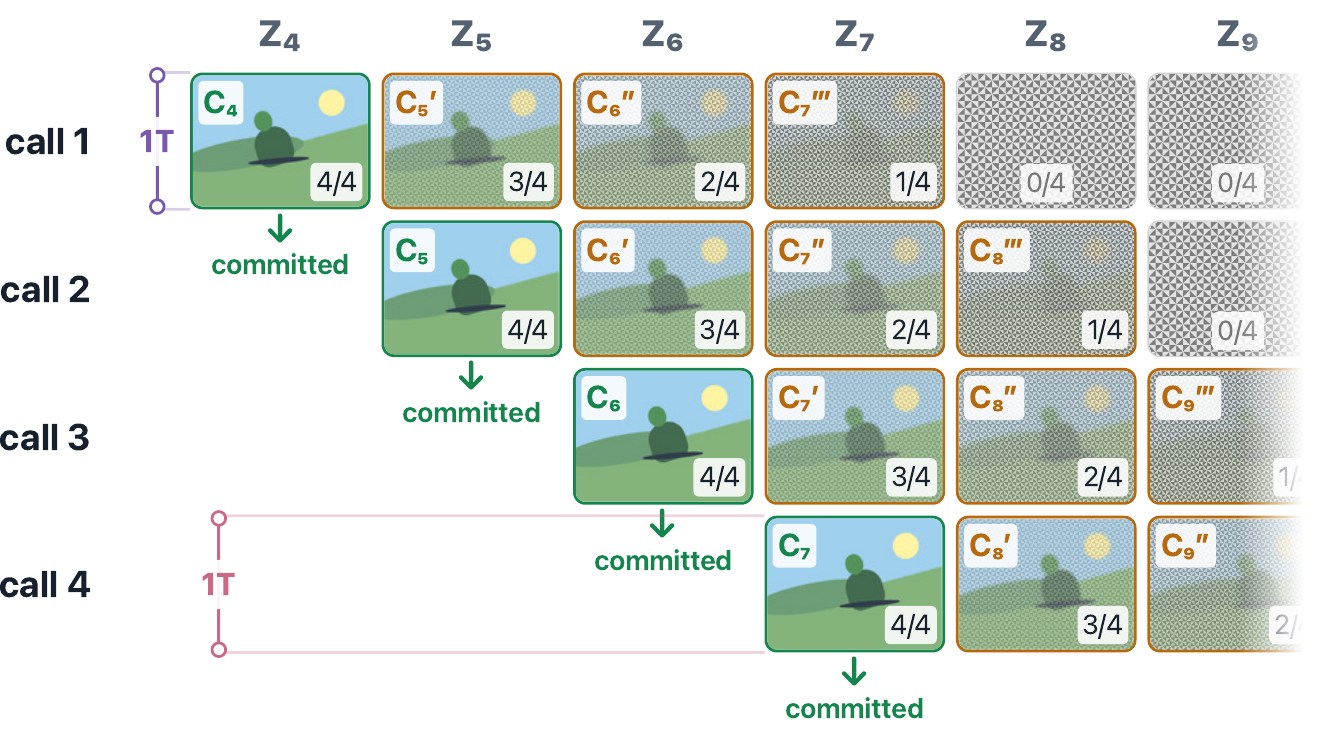}
    \caption{
\textbf{Late-arriving camera inputs in Rolling Forcing (RF).}
RF denoises a moving window of latents at different noise levels. Each latent initially uses speculative poses that are progressively refined ($C_i''' \rightarrow C_i'' \rightarrow C_i'$) as it moves through the window. Its ground-truth (GT) pose $C_i$ arrives only when the latent reaches the front of the window, before its final denoising step. This further reduces the maximum latency from $4T$ to $T$, as every latent now follows the same timing pattern as $Z_7$ in the SF example in \cref{fig:late-arrival-in-selfforcing}.
}
    \label{fig:late-arrival-in-rollingforcing}
\end{figure}

To further reduce latency, we integrate our approach with Rolling Forcing (RF)~\cite{liu2025rolling}, as illustrated in \cref{fig:late-arrival-in-rollingforcing}. In its original form, RF incurs a latency of $NT$, as each latent must wait for its GT camera pose before entering the denoising window. With our approach, the moving window can begin denoising each latent before its GT pose arrives and incorporate the actual pose only at the final step. This reduces latency to around $NT/M$, where $M$ is the number of denoising steps, by overlapping input waiting with latent generation and hiding much of the denoising latency.

Correcting partially denoised latents to match newly revised camera poses is nontrivial, as it essentially requires synthesizing novel views from existing latent representations. Inspired by InfCam~\cite{kim2025infinite}, we use infinite-homography warping~\cite{Hartley_Zisserman_2004} to reproject the latents and introduce a modified DMD~\cite{yin2024one} fine-tuning strategy that enables the denoiser to jointly correct viewpoint changes and remove noise.

\begin{figure*}[!t]
    \centering
    \includegraphics[width=\linewidth]{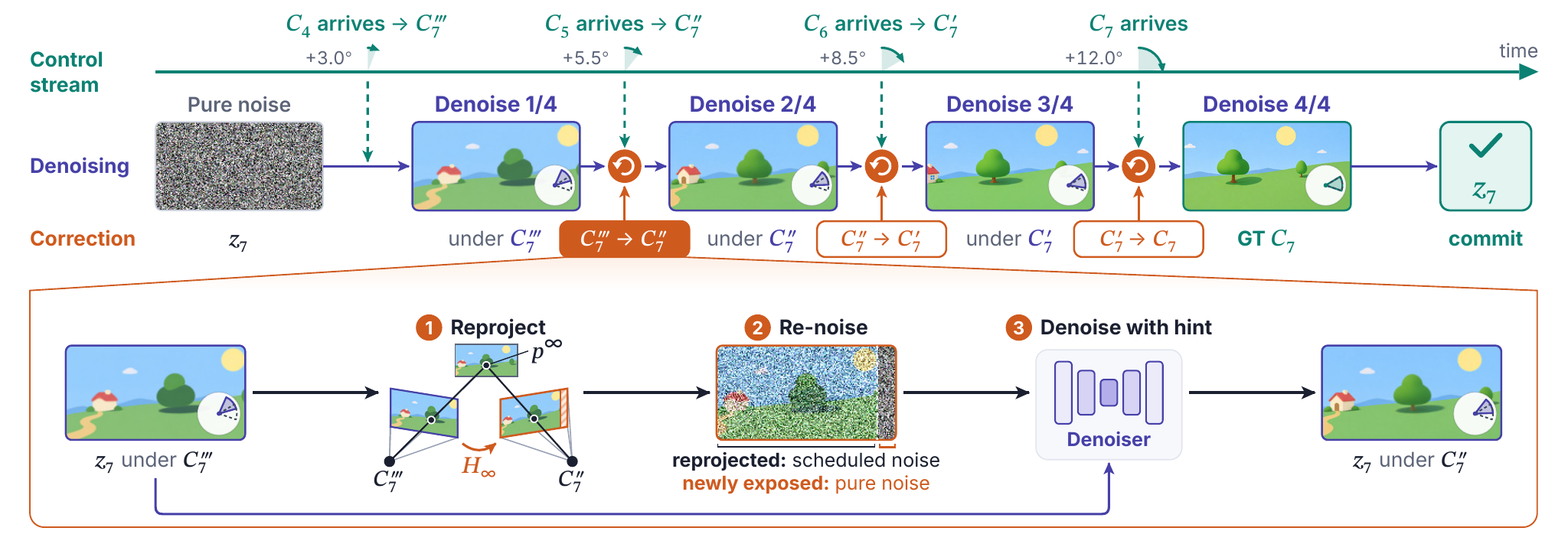}
    \caption{\textbf{Joint denoising and camera correction.}
    \textit{Top:} Denoising of $z_7$ begins with the predicted pose $C_7'''$ when $C_4$ arrives. Each subsequent camera input updates the prediction, and the latent is corrected as denoising proceeds. The final step uses the ground-truth pose $C_7$. \textit{Bottom:} We detail the correction from $C_7'''$ to $C_7''$: the latent is reprojected to the updated view $C_7''$, using infinite-homography $H_\infty$, re-noised with scheduled noise in reprojected regions and pure noise in newly exposed regions, and passed to the denoiser with the previous latent as a hint to jointly correct the viewpoint and remove noise. Arcs along the control stream show the evolving estimates of $C_7$'s yaw, while compasses compare the current estimate (filled) with the GT yaw (dashed), with rotations exaggerated by $7\times$ for clarity.}
    \label{fig:main-pipeline}
\end{figure*}

To summarize, our main technical contributions are:
\begin{itemize}
    \item We introduce a speculative inference framework that begins generation with predicted camera controls and corrects intermediate latents as ground-truth inputs arrive. It integrates naturally with both Self-Forcing and Rolling-Forcing, substantially reducing response latency.
    \item We develop an efficient camera-aware latent correction method that combines infinite-homography warping with modified DMD fine-tuning, preserving camera control accuracy and visual quality under low-latency inference.
\end{itemize}

\section{Related Work}

\paragraph{Interactive video world models.}
Video world models enable interactive world exploration by autoregressively generating future frames conditioned on user inputs~\cite{wang2026matrix,lingbot-world-v2,huang2026solarwmopendatascalable,sun2025worldplay,hyworld2026}. Advances in autoregressive (AR) video generation~\cite{huang2025selfforcing,liu2025rolling}, few-step distillation~\cite{yin2024one,yin2024improved,wu2026sgmd}, and efficient KV-cache management~\cite{ma2026flow,ji2026forcing} have pushed these models toward real-time frame rates. However, fast generation does not guarantee low response latency. Our work aims to reduce this latency while maintaining high frame rates.

\paragraph{Reduce latency in real-time rendering.}
Low latency has long been a key goal in real-time graphics, the traditional approach to building interactive visual worlds. A common strategy is to predict future frames, either by reprojecting existing frames using predicted motion~\cite{beeler2016asynchronous,dlss4} or through learned frame extrapolation~\cite{wu2024gffe,guo2021extranet,wu2023extrass}. Closer to our approach, Outatime~\cite{Lee:2015:Outatime} predicts future user inputs and speculatively renders their outcomes before the actual inputs arrive, correcting or rolling back when predictions are wrong. We follow the same principle of computing ahead of future inputs, but apply it within the video generative models.

\paragraph{Speculative decoding and generation}
Speculative decoding accelerates autoregressive language models by predicting tokens with a lightweight model and verifying them with the target model~\cite{pmlr-v202-leviathan23a,3618408}. Next-Frame Diffusion~\cite{cheng:2025:playing} extends this idea to video generation by speculating future frames under the current discrete action and discarding them when the actual action differs. Such regeneration introduces variable computation, leading to fluctuating FPS and latency. ActionSplice~\cite{taghavi2026actionsplice} handles a relevant problem of action editing during generation, by learning a residual corrector for the intermediate state, avoiding a full restart.

\paragraph{Camera-controlled video generation models.}
Camera-controlled video generation enables explicit viewpoint control through a prescribed camera trajectory~\cite{wang2024motionctrl,he2024cameractrl,he2025cameractrliidynamicscene}. Recent video-to-video methods further re-render existing dynamic scenes under new camera trajectories~\cite{Hoorick:2024:GCD,bai2025recammaster,kim2025infinite}. We view the correction of a partially denoised latent as a small camera re-targeting problem, moving the latent frame from a speculative pose toward the newly arrived refined pose. Inspired by InfCam~\cite{kim2025infinite}, we also use infinite-homography warping to provide a geometric cue for this correction.

\section{Our Method}

As illustrated in \cref{fig:main-pipeline}, to achieve low latency, we begin denoising with a predicted camera pose before the actual input arrives, using our camera prediction model (\cref{sec:prediction-model}). As updated camera poses become available, we reproject the partially denoised latent to the new viewpoint (\cref{sec:latent-warping}) and continue denoising with a fine-tuned model that jointly removes noise and corrects viewpoint changes (\cref{sec:learning-correction}).

\subsection{Camera prediction model}
\label{sec:prediction-model}

Starting denoising before the actual camera poses arrive requires predicting future poses. Accurate predictions are important because they reduce the mismatch with ground-truth poses and the amount of correction needed. Ideally, perfect predictions would eliminate the need for correction entirely.

\begin{table}[t]
\centering
\small
\setlength{\tabcolsep}{4pt}
\caption{Camera prediction error, averaged over the next three poses (first section) and reported separately (second section).} \label{tab:camera_main}
\begin{tabular*}{\columnwidth}{@{\extracolsep{\fill}}lrr@{}}
\toprule
Method & Rotation ($^\circ$) $\downarrow$ & Translation $\downarrow$ \\
\midrule
Best heuristic, per metric & 3.086 & 0.4869 \\
Ours, all leads           & \textbf{2.271} & \textbf{0.3646} \\
\midrule
Ours, $C'$                & 1.225 & 0.2408 \\
Ours, $C''$               & 2.232 & 0.3654 \\
Ours, $C'''$              & 3.368 & 0.4897 \\
\bottomrule
\end{tabular*}
\end{table}

\begin{figure}
    \centering
    \includegraphics[width=\linewidth]{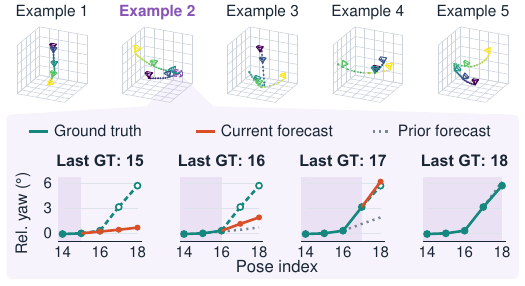}
    \caption{\textbf{Camera pose forecasting.} \textit{Top:} Five diverse training trajectories. \textit{Bottom:} Relative yaw of frame 14–18 in Example 2. Each panel shows the \textcolor[HTML]{D2482C}{updated forecast (orange)} based on new observed poses, alongside the \textcolor[HTML]{6D798A}{previous forecast (dotted gray)} and \textcolor[HTML]{1A7B72}{future ground truth (dashed teal)}. As poses 16 and 17 arrive, the predicted yaw of pose 18 approaches ground truth gradually.}
    \label{fig:trajectory-examples}
\end{figure}

Let $C_t$ denote the latest observed camera pose. We predict the next three poses, $C'_{t+1}$, $C''_{t+2}$, and $C'''_{t+3}$, where the number of primes indicates the prediction horizon. We use a lightweight regression Transformer $F_\theta$ that takes up to 20 observed poses and their timestamps, expressed relative to $C_t$, to predict future poses. The model is trained on 44,737 camera trajectories sampled from the SolarWM training set~\cite{huang2026solarwmopendatascalable}, using horizon-normalized translation and geodesic rotation losses. As shown in \cref{tab:camera_main}, our learned forecaster consistently outperforms heuristic baselines, with further details provided in the supplementary material.

At inference, each arriving camera pose replaces its prediction, and the remaining future poses are re-predicted from the updated history. Thus, the estimate of a specific pose evolves from $C_{t+3}^{\prime\prime\prime}$ through $C_{t+3}^{\prime\prime}$ and $C_{t+3}^{\prime}$ until the ground-truth pose $C_{t+3}$ arrives. This provides a progressive refinement in general: as shown in \cref{tab:camera_main} and \cref{fig:trajectory-examples}, prediction error decreases as the forecast horizon shortens.

\subsection{Latent infinite-homography warping}
\label{sec:latent-warping}

\begin{figure}
\centering
\includegraphics[width=\linewidth]{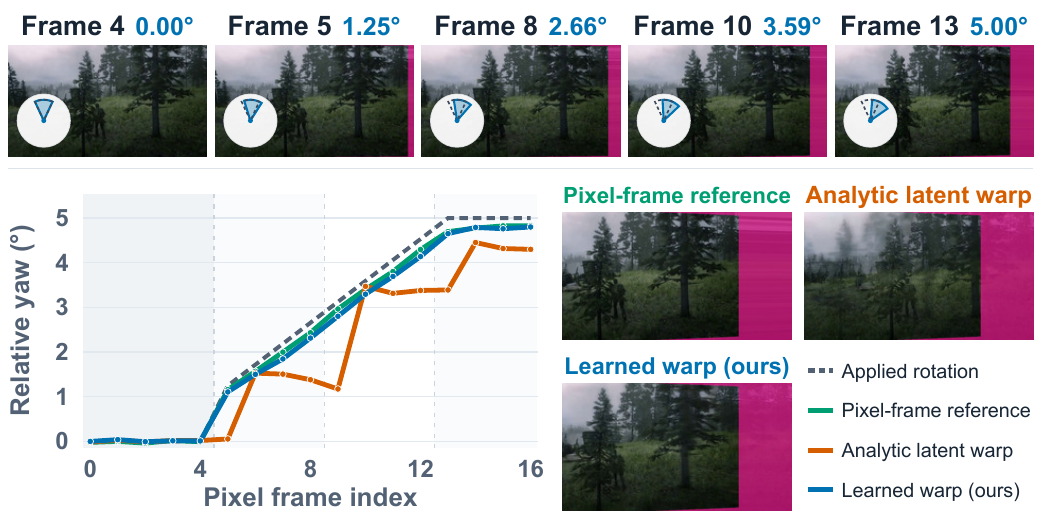}
\caption{\textbf{Limitations of analytic latent warping.}
\textit{Top}: To illustrate, we rotate a clean video along a smooth $0$--$5^\circ$ yaw trajectory; the compass shows the
applied yaw (filled) against the source view (dashed), exaggerated $6\times$. We compare \textcolor[HTML]{009E73}{per-pixel-frame warping}, direct \textcolor[HTML]{D55E00}{analytic latent warping}, and \textcolor[HTML]{0072B2}{our learned warp}, trained to reproduce
pixel-frame warping but directly in latent space. \textcolor[HTML]{D00080}{Magenta} indicates regions outside the source view.
\textit{Bottom left}: Relative yaw estimated with ViPE~\cite{huang2025vipe} shows stepped motion under analytic latent warping, while our learned warp follows the smooth motion.
\textit{Bottom right}: A sudden $10^\circ$ rotation produces ghosting artifacts under analytic latent
warping, while our learned warp shows coherent results. No re-noising or denoising is applied.}
\label{fig:latent-warping}
\end{figure}

In multi-step DMD sampling~\cite{yin2024improved}, each denoising step predicts a clean latent estimate, which is then re-noised to the next scheduled noise level. We leverage these intermediate clean estimates to perform camera correction before continuing denoising.
When a camera pose is updated (e.g., $C_7'''\rightarrow C_7''$), we warp the current clean latent estimate to the updated viewpoint, before re-noising it for the next denoising step, avoiding the difficulty of directly warping noisy latents~\cite{chang2025iwarpednoisetemporallycorrelated}.
Given the relative camera rotation $R$ and intrinsic matrix $K$, the infinite homography is $H_\infty=KRK^{-1}$~\cite{Hartley_Zisserman_2004,kim2025infinite}. Unlike InfCam~\cite{kim2025infinite}, which uses warped source latents as attention context, we directly correct the clean latent estimate during generation to preserve inference efficiency. We also provide the unwarped estimate to the next denoising step through a lightweight adapter.

We find directly applying analytic warping to video latents~\cite{kim2025infinite} introduces two artifacts, as illustrated in \cref{fig:latent-warping}. First, each WAN latent represents four pixel frames, so warping it as a single unit can produce abrupt, step-like motion instead of smooth transitions. Second, WAN's temporally causal VAE encoding introduces dependencies between consecutive latents. Warping a latent without accounting for its predecessors can therefore cause ghosting and overlapping content. While decoding to pixel space, warping each frame independently, and re-encoding avoids these artifacts, the VAE operations are computationally expensive. Instead, we train a lightweight two-level residual 2D U-Net that processes up to three clean latents jointly. 
We leave translation-induced parallax correction to the denoiser~\cite{kim2025infinite}, which receives the updated full camera pose and the saved unwarped clean estimate through the adapter. Further details are provided in the supplementary material.

\begin{figure}
    \centering
    \includegraphics[width=\linewidth]{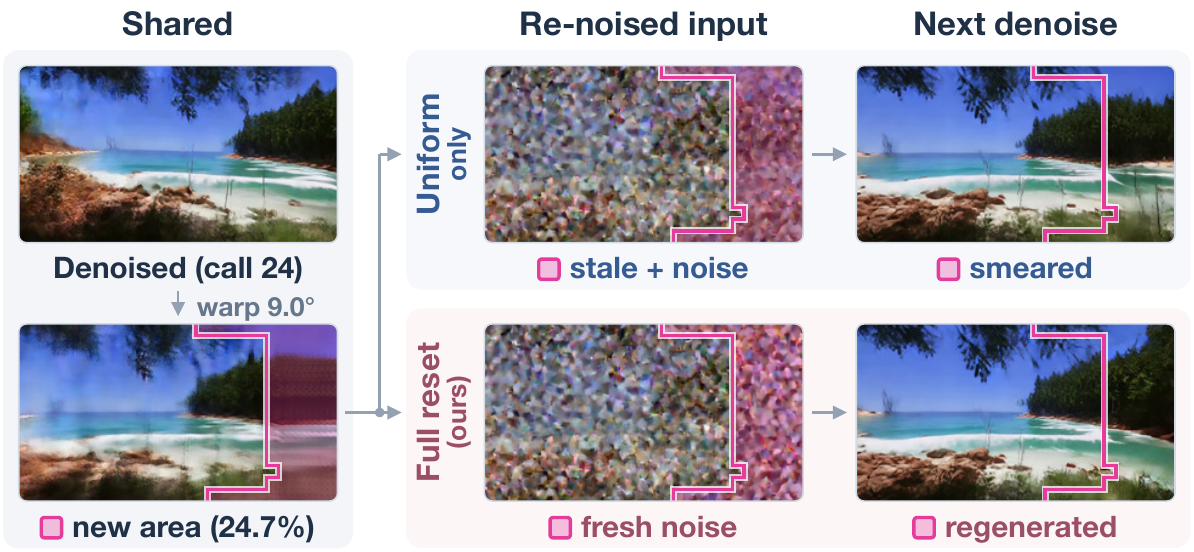}
    \caption{\textbf{Fully re-noising newly exposed regions.} In this example, a large camera correction ($9^\circ$) exposes $24.7\%$ previously unseen regions. We compare two re-noising strategies: \emph{Full reset} (ours) replaces these regions with fresh Gaussian noise, allowing the denoiser to generate content consistent with the surrounding scene. In contrast, \emph{Uniform only} follows the base model's standard re-noising schedule, allowing stale content to persist under the noise and producing smeared, horizontally structured artifacts. Our full reset yields a more natural extension of the visible scene.}
\label{fig:renoise-important}
\end{figure}
\subsection{Learning Late-Arrival Correction}
\label{sec:learning-correction}

Directly applying our predict-then-correct camera conditioning scheme to a frozen pretrained model degrades camera accuracy and visual quality, as shown in our ablation studies and supplementary material. Addressing this degradation requires overcoming two challenges: the model has not learned to handle camera updates during denoising, and warped latents may contain inaccurate foreground parallax or artifacts in newly exposed regions. We address both through visibility-aware re-noising and Distribution Matching Distillation (DMD)~\cite{yin2024one} post-training, which trains the model to jointly denoise and correct camera viewpoints.

\paragraph{Visibility-aware re-noising.}
When a camera update reveals previously unseen regions, warping cannot provide reliable latent content for these areas. Inspired by spatially varying noise schedules for image inpainting~\cite{Kim_2025_CVPR}, we estimate the visible fraction of each latent patch from the camera transformation. After warping, visible patches are re-noised to the next scheduled noise level, while newly exposed patches are reset to the initial noise level, as illustrated in \cref{fig:renoise-important}. We provide the corresponding patch-wise timesteps to the denoiser, allowing both regions to be processed in a single call. Through unified DMD fine-tuning, we train the student to handle these spatially varying noise levels by exposing it to the same mixed-noise states.

\paragraph{Camera-aware DMD post-training.}
We retain the original DMD objective but modify student rollouts to match our late-arrival inference pipeline. A frozen camera predictor provides speculative poses, while a frozen learned warping network corrects clean latent estimates as updated camera poses arrive, followed by visibility-aware re-noising. For DMD training, we select one denoising step from the rollout and replay it with gradients enabled. 
A key design choice is the camera conditioning used by the teacher and critic for scoring: \emph{score=GT} uses the full ground-truth trajectory ($C_4,C_5,C_6,C_7$), encouraging correction toward the final target views, while \emph{score=actual} uses the camera conditions of the selected student call ($C_4,C_5',C_6'',C_7'''$, for example), providing supervision aligned with the current predicted views, which more closely reflects our viewpoint-correction objective. Further details are provided in \cref{sec:camera-aware-dmd}.

\section{Results}
\label{sec:results}
\begin{figure*}
    \centering
    \includegraphics[width=\linewidth]{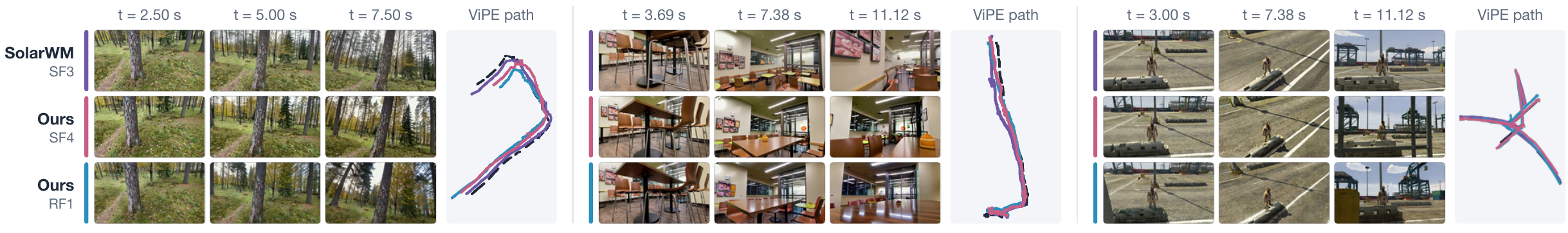}
    \caption{\textbf{Qualitative comparison of video quality and camera control.}
We compare the released SolarWM~\cite{huang2026solarwmopendatascalable} baseline
(\textcolor[HTML]{654B9D}{SF3}) with our speculative Self Forcing (\textcolor[HTML]{BE557A}{SF4})
and Rolling Forcing (\textcolor[HTML]{2983B3}{RF1}) variants on three scenes. Each row shows
three generated frames, with the rotation error ($^\circ$, top) and translation ATE after
alignment (bottom) of the camera path estimated by ViPE~\cite{huang2025vipe}; lower is
better, and the best value per scene is shaded. The right panel overlays each method's
ViPE path on the input camera path (dashed). Our variants keep visual quality and camera
control comparable to the baseline while substantially reducing response latency.}
    \label{fig:qualitive-results}
\end{figure*}

\paragraph{Implementation} 
We build our method on the WAN2.2-5B~\cite{wan2025} variant of SolarWM~\cite{huang2026solarwmopendatascalable}, initializing from its released checkpoints. For fine-tuning, we randomly sample 666,551 video clips from the SolarWM training dataset, which aggregates data from 10 diverse sources~\cite{jiang2026abotworld,ling2023dl3dv,ju2024miradata,bai2025recammaster,wang2025spatialvid,li2025sekai,ye2026mind,kling2026multicamvideo,zhou2025omniworld}. All clips are processed at $480\times864$ resolution and 16 FPS. We train our joint denoising and camera correction model using DMD with 1,000 outer iterations and 199 student updates, with a global batch size of 64 across 8 
GPUs. We use AdamW~\cite{loshchilov2019decoupled} optimizer with learning rates of $1.5\times10^{-6}$, $4\times10^{-7}$, and $1\times10^{-4}$ for the student, critic, and adapter, respectively.
We integrate our method with SF (block size $K$=4) and RF (block size $B$=1), so both use four denoising steps and process four latents per step for a consistent comparison.

\paragraph{Evaluation set.}
We evaluate all methods on 250 held-out test cases spanning all 10 data sources~\cite{jiang2026abotworld,ling2023dl3dv,ju2024miradata,bai2025recammaster,wang2025spatialvid,li2025sekai,ye2026mind,kling2026multicamvideo,zhou2025omniworld}, with clips lasting 5–15 seconds. As baselines, we use the frozen SolarWM SF model with block size $K$=3, matching its training configuration, as well as SF-K4 and RF-B1 variants fine-tuned also for 1,000 iterations using GT camera conditioning during both training and inference.

\label{sec:camera_quality}
\begin{table}[t]
\centering
\footnotesize
\caption{{ViPE~\cite{huang2025vipe} camera trajectory accuracy across methods.} }
\setlength{\tabcolsep}{3pt}
\begin{tabular*}{\columnwidth}{@{\extracolsep{\fill}}lrrrrrr@{}}
\toprule
& \multicolumn{2}{c}{SF-K3}
& \multicolumn{2}{c}{SF-K4}
& \multicolumn{2}{c}{RF-B1} \\
\cmidrule(lr){2-3}\cmidrule(lr){4-5}\cmidrule(l){6-7}
Method
& Rot. & Trans.
& Rot. & Trans.
& Rot. & Trans. \\
\midrule
\multicolumn{7}{@{}l}{\textit{Baseline models}} \\
\quad GT camera
& 4.715 & 1.0765
& 4.588 & \best{1.0455}
& 5.523 & \best{1.0780} \\
\quad Late camera
& -- & --
& 7.202 & 1.2501
& 8.663 & 1.367 \\
\quad + Learned warp
& -- & --
& \second{4.392} & 1.1465
& \second{5.174} & 1.372 \\
\midrule
\multicolumn{7}{@{}l}{\textit{Fine-tuned ours}} \\
\quad \textbf{Our full}
& -- & --
& \best{4.139} & \second{1.0601}
& \best{4.676} & \second{1.1862} \\
\bottomrule
\end{tabular*}
\label{tab:camera-accuracy}
\end{table}

\begin{table*}[t]
\centering
\caption{Visual quality on the common 250-case test set. Our full SF-K4 model
uses score=actual; our full RF-B1 model uses score=GT.}
\footnotesize
\setlength{\tabcolsep}{3.5pt}
{%
\begin{tabular}{lcccccccccc}
\toprule
& \multicolumn{2}{c}{CLIP~\cite{radford2021learning} $\uparrow$}
& \multicolumn{2}{c}{Distribution $\downarrow$}
& \multicolumn{6}{c}{VBench~\cite{huang2024vbench} $\uparrow$} \\
\cmidrule(lr){2-3}\cmidrule(lr){4-5}\cmidrule(lr){6-11}
\multirow{2}{*}{Method}
& \multirow{2}{*}{CLIP-T}
& \multirow{2}{*}{CLIP-F}
& \multirow{2}{*}{FID~\cite{fid}}
& \multirow{2}{*}{FVD~\cite{unterthiner2019accurategenerativemodelsvideo}}
& Aesthetic & Imaging & Temporal & Motion & Subject & Background \\
& & & & &
Quality & Quality & Flickering & Smoothness & Consistency & Consistency \\
\midrule
SF-K3, Frozen, GT camera
& 26.629 & 97.767 & 26.990 & 252.956
& 0.5131 & 0.6644 & 0.9437 & 0.9718 & 0.8268 & 0.9032 \\
\midrule
SF-K4, Baseline, GT camera
& 27.022 & 97.637 & {25.185} & {226.493}
& 0.5144 & 0.6783 & 0.9379 & 0.9714
& 0.8303 & 0.9028 \\
SF-K4, Baseline, Late camera
& 27.151 & {97.842} & 25.238 & 244.800
& 0.5184 & {0.6876} & {0.9425} & {0.9739}
& {0.8419} & {0.9058} \\
\textbf{SF-K4, Our full, Late camera}
& {27.483} & 97.711 & 25.204 & 230.282
& {0.5193} & 0.6837 & 0.9393 & 0.9698
& 0.8352 & 0.9030 \\
\midrule
RF-B1, Baseline, GT camera
& 27.139 & 97.737 & 28.843 & 324.487
& 0.5219 & 0.6760 & 0.9353 & 0.9685
& 0.8233 & 0.8962 \\
RF-B1, Baseline, Late camera
& 27.272 & 97.916 & 29.536 & 343.259
& 0.5243 & 0.6802 & 0.9396 & 0.9696
& 0.8295 & 0.8960 \\
\textbf{RF-B1, Our full, Late camera}
& {26.808} & 97.309 & {27.407} & {249.079}
& 0.5088 & {0.6489} & 0.9447 & 0.9683
& {0.8206} & {0.8979} \\
\bottomrule
\end{tabular}%
}
\label{tab:visual_metrics_250}
\end{table*}

\subsection{Quantitative evaluation}
\paragraph{Camera accuracy}
We estimate the camera trajectory of each generated video using ViPE~\cite{huang2025vipe} and then compare it against the input trajectory. Following ReCamMaster~\cite{bai2025recammaster}, we report the scene-averaged geodesic rotation error  and mean translation error after global trajectory alignment.
As shown in \cref{tab:camera-accuracy}, directly applying our predict-then-correct camera conditioning scheme to baseline models trained only with GT camera inputs substantially degrades camera accuracy.
Introducing our warping alone already mitigates much of this degradation, particularly in rotation accuracy, and our full method further improves both metrics. 

\paragraph{Visual quality.}
We evaluate generated video quality using Fréchet Inception Distance (FID)~\cite{fid}, Fréchet Video Distance (FVD)~\cite{unterthiner2019accurategenerativemodelsvideo}, CLIP-based metrics~\cite{radford2021learning}, and six official VBench~\cite{huang2024vbench} dimensions, as reported in \cref{tab:visual_metrics_250}. For FID and FVD, we compare generated videos against real clips using 16 temporally matched frames per case, excluding the shared starting frame, and compute both metrics over the full evaluation set. Directly applying our late-arrival camera schedule to baseline models trained only with GT cameras can degrade video quality, particularly FVD. After fine-tuning with camera correction, our full method restores video quality. SF-K4 even outperforms the pretrained GT-camera baseline in both FID and FVD, while RF-B1 can also achieve comparable results.

\subsection{Qualitative results}
We present qualitative comparisons across diverse scenes and camera trajectories in \cref{fig:qualitive-results}. Both our SF and RF variants closely follow the intended camera motion, even for challenging trajectories with complex turns and changes in viewing direction, as shown by the ViPE-estimated camera paths. Despite starting denoising with predicted camera poses and correcting them later, both variants maintain visual quality comparable to the baseline, preserving scene appearance and temporal consistency. These results show the effectiveness of our approach across first- and third-person scenarios in both indoor and outdoor environments.

\subsection{Latency and throughput}
\label{sec:latency}

\paragraph{Setup.}
We benchmark all methods on a single 
GPU across 10 scenes of 21 latents each, with three runs per scene after two warm-up rollouts. Camera inputs are released according to each method's schedule, ensuring no ground-truth pose is used before its arrival. We compare against SF-K4 and RF-B1 baselines without speculative camera correction. Latency is measured from camera arrival to latent completion, reporting both maximum and average latency for SF and average latency for RF over steady-state latents. Throughput counts four RGB frames per latent, excluding model loading and VAE decoding. 

\begin{figure*}
    \centering
    \includegraphics[width=\linewidth]{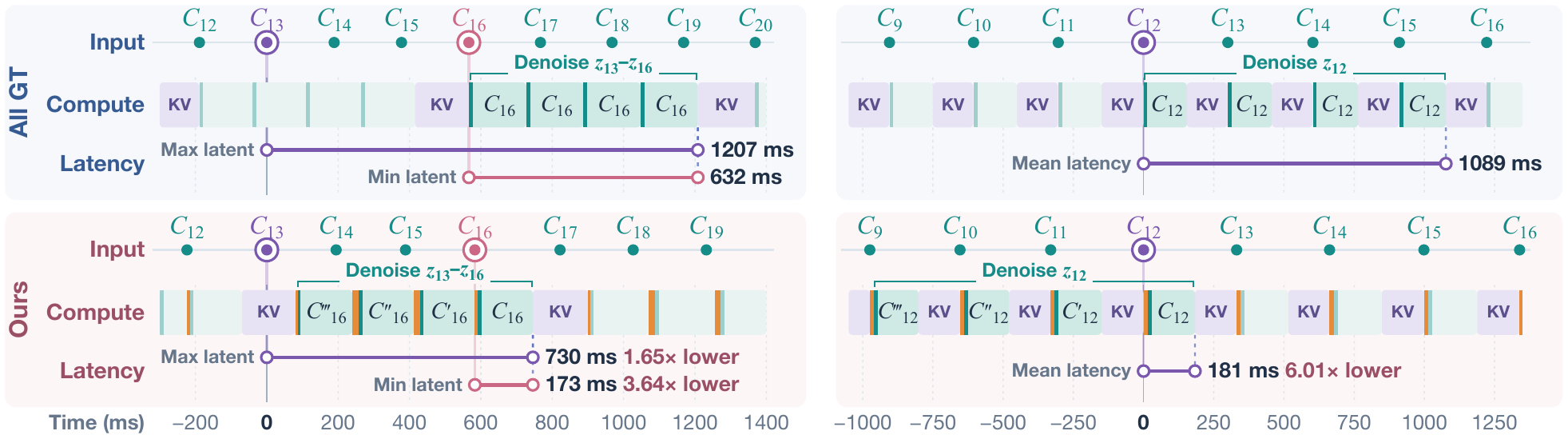}
\caption{
\textbf{Measured input-to-latent timelines on a single 
GPU.} We compare the generation timelines of Self-Forcing (SF, $K{=}4$, left) and Rolling Forcing (RF, $B{=}1$, right), either waiting for all ground-truth camera inputs before generation (All GT, top) or using our late-arrival approach (Ours, bottom). Dots mark camera input arrivals $C_i$. \textcolor[HTML]{158C88}{\textbf{Teal}} boxes represent denoising calls, labeled by the camera pose used for the tracked latent, progressing from predicted poses ($C_{12}'''$, $C_{12}''$, $C_{12}'$) to ground truth ($C_{12}$) in our method. \textcolor[HTML]{7958AD}{\textbf{Lavender}} boxes indicate clean KV-cache commits, while \textcolor[HTML]{E58B3A}{\textbf{orange}} slivers indicate the cost of pose prediction and latent correction. Bottom bars show the latency from camera input arrival to latent completion. All timings are averaged over 30 runs and across different windows.
}
\label{fig:latency-timeline}
\end{figure*}

\paragraph{Camera arrival.}
Since latency depends on camera arrival times, we evaluate two schedules. Under the \emph{compact schedule}, generation proceeds continuously without waiting, with no strict uniform arrival interval. For RF, each camera arrives at its first use; for SF, four cameras arrive at uniform intervals within each block, with latency estimated from profiled execution times. Under \emph{uniform arrival}, cameras arrive at fixed intervals matched to each method's sustainable throughput, and generation waits when required inputs are unavailable. Here, we focus on the compact schedule and provide uniform-arrival results in \cref{sec:suppl-latency-throughput}.

\paragraph{Denoising and clean KV commits.}
\Cref{fig:latency-timeline} shows a representative timeline with averaged operation timings. In practice, both methods perform clean KV-cache commits in addition to denoising calls, costing roughly as much as one denoising call. SF commits once per K-latent block, while RF commits once per denoising call, resulting in lower throughput for RF. Since commits only update the context for future generation, a latent is ready after its final denoising call. so we measure latency only up to this point.

\paragraph{Latency.}
For SF, our method reduces maximum latency from 1,207 to 730\,ms ($1.65\times$ speedup) and mean latency from 920 to 452\,ms ($2.04\times$). Maximum latency is particularly important because frames must be presented at a uniform rate. 
For RF, our method reduces mean latency from 1,089 to 181\,ms ($6.01\times$).
The larger speedup for RF comes from overlapping most denoising steps with input waiting, leaving only one denoising step of latency.

\paragraph{Throughput and overhead.}
Our method introduces only modest runtime overhead. Camera prediction takes only 2.46 ms per latent for SF and 3.29 ms for RF, while latent correction adds 6.59 and 9.47 ms, respectively. As a result, throughput decreases by only 5.6\% for SF (20.70 to 19.54 FPS) and 4.9\% for RF (12.90 to 12.27 FPS). A more detailed time breakdown is presented at \cref{sec:suppl-latency-throughput}.

\begin{table}[t]
\centering
\footnotesize
\caption{We compare the effects of fine-tuning, analytic versus learned warping, unwarped-latent guidance, and reversing the roles of warped and unwarped latents, using RF-B1 as an example.}
\label{tab:guidance_necessity}
\setlength{\tabcolsep}{3pt}
{%
\begin{tabular}{@{}lrrrrr@{}}
\toprule
RF-B1 configuration & Rot. $\downarrow$ & Trans. $\downarrow$
                    & FID $\downarrow$ & FVD $\downarrow$ \\
\midrule

Pretrained, no correction          & 10.016 & 1.638 & 36.706 & 437.794 \\
Fine-tuned, no correction          &  8.229 & 1.481 & 31.125 & 374.359 \\
Fine-tuned, analytic warp          &  7.127 & 1.574 & 35.727 & 345.683 \\
Fine-tuned, learned warp           &  5.323 & 1.310 & 30.104 & 305.707 \\
Fine-tuned, reversed guidance      & 8.364 & 1.541 & 33.155	 & 310.233 \\
\textbf{Fine-tuned, ours full}     & \best{4.676} & \best{1.186}
                                  & \best{27.407} & \best{249.079} \\
\bottomrule
\end{tabular}
}
\end{table}

\begin{table}[t]
\centering
\footnotesize
\caption{Full-model rollouts with different camera predictors.}
\setlength{\tabcolsep}{3pt}
{%
\begin{tabular}{llrrrr}
\toprule
Method & Camera predictor
& Rot. ($^\circ$) $\downarrow$
& Trans. $\downarrow$
& FID $\downarrow$
& FVD $\downarrow$ \\
\midrule
SF-K4 & Our predictor
& \best{4.139} & \best{1.0601} & \best{25.204} & {230.282} \\
SF-K4 & Linear fit (last-4)
& 4.897 & 1.1167 & 26.841 & \best{227.860}\\
\midrule
RF-B1 & Our predictor
& \best{4.676} & \best{1.1862} & \best{27.407} & \best{249.079} \\
RF-B1 & Linear fit (last-4)
& 5.190 & 1.3078 & 28.458 & 250.607 \\
\bottomrule
\end{tabular}%
}
\label{tab:camera_predictor_ablation}
\end{table}

\begin{table}[t]
\centering
\footnotesize
\caption{Comparison of using different DMD scoring strategies.}
\setlength{\tabcolsep}{3pt}
{%
\begin{tabular}{lrrrr}
\toprule
Method
& Rotation ($^\circ$)
& Translation
& FID
& FVD \\
\midrule
SF-K4, score=GT
& 4.812 & 1.1422 & 25.226 & 231.953 \\
\textbf{SF-K4, score=actual}
& \best{4.139} & \best{1.0601}
& \best{25.204} & \best{230.282} \\
\midrule
\textbf{RF-B1, score=GT}
& \best{4.676} & \best{1.1862}
& \best{27.407} & \best{249.079} \\
RF-B1, score=actual
& 5.136 & 1.2454 & 30.942 & 265.687 \\
\bottomrule
\end{tabular}%
}
\label{tab:sf_rf_camera_fid_fvd}
\end{table}

\subsection{Ablation studies}

\paragraph{Warping and guidance design}
We ablate the effects of fine-tuning, latent warping, and guidance design using RF-B1, as shown in \cref{tab:guidance_necessity}. Fine-tuning the model with our late-arrival camera conditioning scheme, but without any explicit correction mechanism, yields only limited improvements in camera accuracy and visual quality over the frozen pretrained model. Adding analytic warping during fine-tuning further reduces rotation error and FVD, while replacing it with our learned warping method yields substantially greater improvements. Our full method achieves the best results across all four metrics, demonstrating the benefits of combining learned warping with unwarped-latent guidance.
We also evaluate the reversed design, which uses warped latents as guidance while denoising unwarped latents, but find it less effective than our proposed approach.

\paragraph{Effect of camera prediction.}
We compare our learned camera predictor with a linear extrapolation heuristic fitted to the latest four poses in \cref{tab:camera_predictor_ablation}. Our predictor substantially reduces both rotation and translation errors, demonstrating that more accurate predictions reduce the need for subsequent correction and help preserve camera control accuracy.

\paragraph{DMD scoring strategy.}
We compare two camera-conditioning strategies for DMD scoring in \cref{tab:sf_rf_camera_fid_fvd}. Interestingly, the preferred strategy differs between SF and RF: scoring with the actual camera conditions improves all four metrics for SF-K4, while scoring with the full ground-truth trajectory performs better for RF-B1. This suggests that the optimal DMD scoring strategy depends on the underlying inference framework and its camera-conditioning schedule.

\begin{table}[t]
\centering
\scriptsize
\caption{\textbf{Extension to SF-K5 and RF-B2.} $^\dagger$ The baseline uses the original SF-K3 model waiting all GT inputs. }
\setlength{\tabcolsep}{4pt}
\begin{tabular*}{\columnwidth}{@{\extracolsep{\fill}}lrrrrrr@{}}
\toprule
Method
& Rot. ($^\circ$) $\downarrow$
& Trans. $\downarrow$
& FID $\downarrow$
& FVD $\downarrow$
& FPS $\uparrow$
& Latency $\downarrow$ \\
\midrule
Baseline $^\dagger$
& 4.715 & 1.0765 & 26.990 & 252.956 & 16.61 & 1099 ms \\
SF-K4
& 4.139 & \best{1.0601} & \best{25.204} & \best{230.282} & 19.54 & 730 ms \\
SF-K5
& \best{3.903} & 1.0833 & 25.074  & 236.790 & \best{21.95} & 866 ms \\
RF-B1
& 4.676 & 1.1862 & 27.407 & 249.079 & 12.27 & \best{181 ms} \\
RF-B2
& 5.556 & 1.3831 & 32.978 & 281.169 & 19.18 & 339 ms \\
\bottomrule
\end{tabular*}
\label{tab:camera_fid_fvd_speed_250}
\end{table}

\section{Discussion}

\begin{figure}
    \centering
    \includegraphics[width=\linewidth]{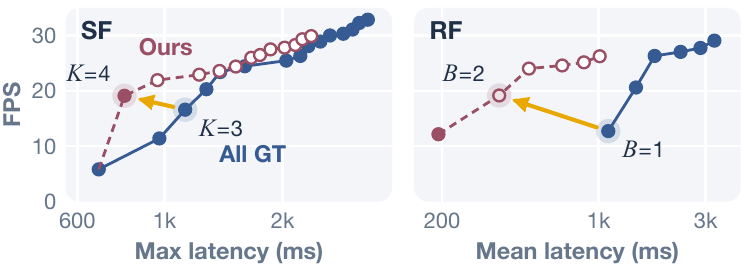}
    \caption{\textbf{Latency–throughput Pareto frontier.} By using larger block sizes, our method can achieve both higher FPS and lower latency than the baseline, as indicated by the yellow arrows.}
\label{fig:pareto-frontier}
\end{figure}

\paragraph{Extending to Other Block Sizes.}
Our late-arrival camera conditioning also supports different block sizes. For SF-K5, we wait for two GT camera inputs before starting our existing pipeline, requiring only inference-time changes to SF-K4. For RF-B2, we process two new latents per rolling step and fine-tune using the same schedule as RF-B1. As shown in \cref{tab:camera_fid_fvd_speed_250}, SF-K5 maintains comparable camera accuracy and visual quality, while RF-B2 achieves reasonable performance.
Larger blocks generally improve FPS but also increase latency. At the same block size, our method substantially reduces latency with only a small decrease in FPS. This allows us to use larger blocks and achieve both higher FPS and lower latency than smaller-block baselines, as illustrated in \cref{fig:pareto-frontier}. For example, our SF-K4 outperforms the original SolarWM SF-K3 in both metrics, as highlighted by the yellow arrows. However, larger blocks may also reduce camera accuracy and visual quality, introducing a trade-off between efficiency and generation quality.

\begin{figure}
    \centering
    \includegraphics[width=\linewidth]{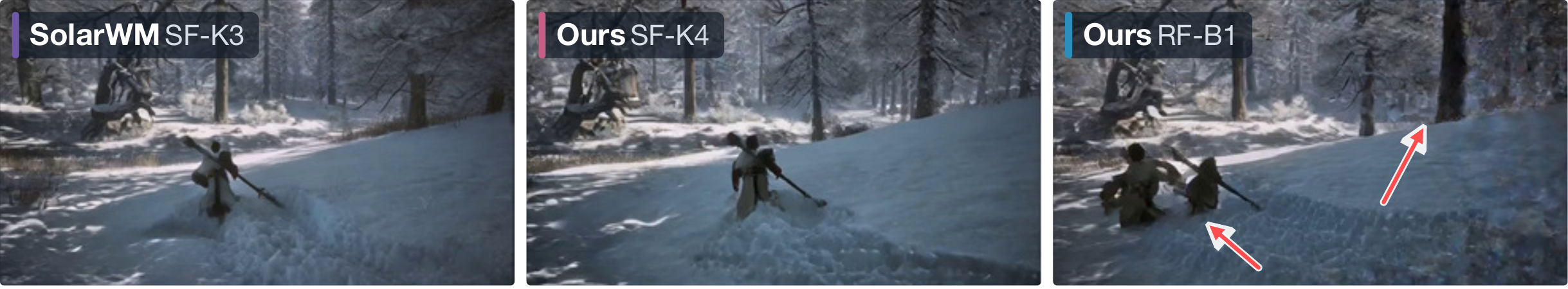}
    \caption{\textbf{Artifacts under large corrections.} Large viewpoint changes can introduce visual artifacts, particularly in RF-B1.}
\label{fig:large-correction-artifacts}
\end{figure}

\paragraph{Limitations.}
While our method shows promising results, large camera corrections can still introduce artifacts, particularly in RF-B1. As shown in \cref{fig:large-correction-artifacts}, a sudden $18^\circ$ correction can cause excessive warping that duplicates or displaces foreground characters, while newly exposed regions may receive insufficient denoising. Future work could explore better warping and spatially adaptive re-noising~\cite{Kim_2025_CVPR} and denoising~\cite{choi2026speculative} to better handle these challenging cases.

\paragraph{Other Input Conditioning Types.}
While our method focuses on camera conditioning, the predict-then-correct framework could extend to other control signals. For example, code-driven world models with underlying 3D scene proxies~\cite{chen2026codeworldmodelcoding,zhang2026matrixgame40harnessingvideo,li2026cocodeworldshared3dproxy} could pre-render future proxy states and leverage depth-aware warping for more accurate latent correction, potentially reducing artifacts and achieving similar latency benefits under more general forms of user control.

\section{Conclusion}

We introduce a method to substantially reduce input-to-latent latency in camera-conditioned video world models by starting denoising with predicted camera poses and progressively correcting intermediate latents as actual inputs arrive. We combine learned infinite-homography warping with visibility-aware re-noising to guide viewpoint correction and mitigate warping artifacts. Experiments demonstrate significant latency reductions while maintaining comparable camera control accuracy and visual quality.

\section*{LLM Usage Statement}
We used OpenAI Codex and Anthropic Claude Code to assist with code implementation, writing refinement, and literature review. AI tools were also used to assist in creating illustrations based on actual materials and results. The AI-assisted content was reviewed and refined by the authors.

{
    \small
    \bibliographystyle{ieeenat_fullname}
    \bibliography{main}
}

\clearpage
\setcounter{page}{1}
\maketitlesupplementary

\begin{strip}
\centering
\includegraphics[width=\linewidth]{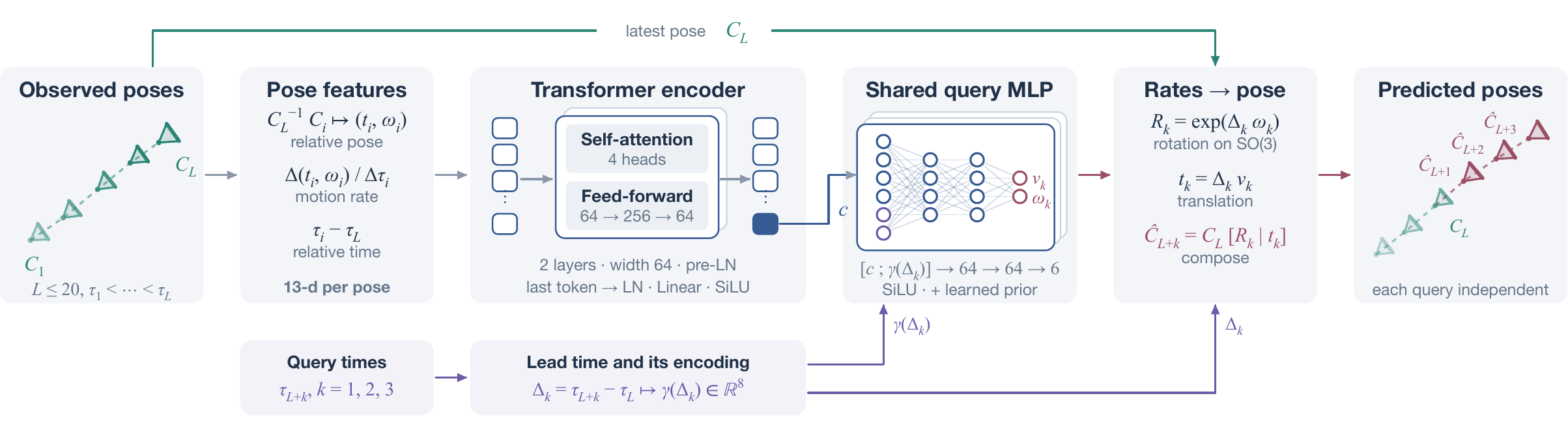}
\captionsetup{hypcap=false}
\captionof{figure}{
{\textbf{Camera pose predictor.}
Each observed pose is encoded relative to the latest camera $C_L$, together with its motion rate and time offset.
A small transformer encoder (2 layers, width 64) summarizes the history into a context vector $c$.
For each query time $\tau_{L+k}$, a shared MLP maps $c$ and an encoding $\gamma(\Delta_k)$ of the lead time to translational and angular rates $(v_k, \omega_k)$.
These are scaled by $\Delta_k$ and composed with $C_L$ to give the predicted pose $\hat{C}_{L+k}$.
Each query is predicted independently.}
}
\captionsetup{hypcap=true}
\label{fig:camera-predictor-architecture}%
\end{strip}

\section{Camera Pose Prediction Details}

\subsection{Heuristic baselines for camera prediction}
\label{sec:camera_prediction_baselines}

We compare our learned camera predictor with five deterministic extrapolation baselines. At each prediction point, all methods observe the same ground-truth camera history $\{(R_i,\mathbf{p}_i,t_i)\}_{i\leq n}$ and predict the next three latent camera poses at the corresponding query times. Here, $R_i\in\mathrm{SO}(3)$ and $\mathbf{p}_i\in\mathbb{R}^3$ denote the camera orientation and center, respectively.

\begin{enumerate}
    \item \emph{\textbf{Hold-last}} repeats the latest pose $(R_n,\mathbf{p}_n)$.
    \item \emph{\textbf{Last-two linear}} estimates translational and angular velocities from the two most recent poses and extrapolates with constant velocity.
    \item \emph{\textbf{Last-four linear}} estimates constant velocities by least-squares fitting the four most recent poses, or all available poses if fewer than four are observed. Rotations are fitted in logarithmic coordinates relative to $R_n$.
    \item \emph{\textbf{Velocity blend}} averages the velocity estimates from the last-two and last-four baselines.
    \item \emph{\textbf{Last-three quadratic}} fits second-order trajectories to the three most recent camera centers and relative rotation vectors, anchored at the latest observed pose.
\end{enumerate}

SF-K4 and RF-B1 share the three-pose predictor, which queries poses at distinct future times using the offset $\Delta t=t-t_n$. The constant-velocity baselines predict
\begin{equation}
    \hat{\mathbf{p}}(t)=\mathbf{p}_n+\Delta t\,\mathbf{v},
    \qquad
    \hat R(t)=R_n\operatorname{Exp}(\Delta t\,\boldsymbol{\omega}),
\end{equation}
where $\mathbf{v}$ and $\boldsymbol{\omega}$ are the estimated translational and angular velocities, respectively. The quadratic baseline additionally includes terms of order $(\Delta t)^2$.

\newcommand{\predci}[2]{\shortstack[c]{#1\\[-1pt]{\scriptsize [#2]}}}

\begin{table*}[t]
\centering
\small
\setlength{\tabcolsep}{10pt}
\caption{Prediction error by lead on 250 test scenes. Each cell reports the scene-averaged error and its 95\% scene-bootstrap confidence interval. All leads cover 250 scenes, with 10,609, 10,608, and 10,479 valid predictions for leads 1, 2, and 3, respectively.}\label{tab:camera_prediction_by_lead}
\begin{tabular}{lcccccc}
\toprule
& \multicolumn{2}{c}{Lead 1}
& \multicolumn{2}{c}{Lead 2}
& \multicolumn{2}{c}{Lead 3} \\
\cmidrule(lr){2-3}\cmidrule(lr){4-5}\cmidrule(lr){6-7}
Method
& Rot. ($^\circ$) $\downarrow$ & Trans. $\downarrow$
& Rot. ($^\circ$) $\downarrow$ & Trans. $\downarrow$
& Rot. ($^\circ$) $\downarrow$ & Trans. $\downarrow$ \\
\midrule
Hold-last & \predci{2.186}{1.970,\,2.407} & \predci{0.4304}{0.3758,\,0.4893} & \predci{3.998}{3.591,\,4.424} & \predci{0.7480}{0.6607,\,0.8412} & \predci{5.761}{5.166,\,6.380} & \predci{1.0531}{0.9354,\,1.1783} \\
Last-two linear & \predci{1.647}{1.403,\,1.901} & \predci{0.3541}{0.2738,\,0.4443} & \predci{3.219}{2.749,\,3.700} & \predci{0.6219}{0.4845,\,0.7767} & \predci{4.996}{4.290,\,5.714} & \predci{0.9000}{0.7107,\,1.1143} \\
Last-four linear & \predci{1.676}{1.436,\,1.919} & \predci{0.2982}{0.2356,\,0.3690} & \predci{3.128}{2.671,\,3.597} & \predci{0.4897}{0.3877,\,0.6060} & \predci{4.729}{4.042,\,5.439} & \predci{0.6760}{0.5402,\,0.8291} \\
Velocity blend & \predci{1.598}{1.367,\,1.833} & \predci{0.3124}{0.2442,\,0.3892} & \predci{3.034}{2.594,\,3.476} & \predci{0.5248}{0.4131,\,0.6507} & \predci{4.646}{3.982,\,5.319} & \predci{0.7409}{0.5901,\,0.9099} \\
Last-three quadratic & \predci{2.672}{2.255,\,3.116} & \predci{0.6069}{0.4665,\,0.7635} & \predci{6.697}{5.689,\,7.761} & \predci{1.4801}{1.1375,\,1.8650} & \predci{11.684}{10.061,\,13.361} & \predci{2.7272}{2.0967,\,3.4358} \\
\midrule
\textbf{Learned (Ours)} & \predci{\textbf{1.225}}{1.046,\,1.411} & \predci{\textbf{0.2408}}{0.1886,\,0.2989} & \predci{\textbf{2.232}}{1.904,\,2.575} & \predci{\textbf{0.3654}}{0.2886,\,0.4516} & \predci{\textbf{3.368}}{2.879,\,3.876} & \predci{\textbf{0.4897}}{0.3912,\,0.5989} \\
\bottomrule
\end{tabular}
\end{table*}

\subsection{Our camera prediction model}

\paragraph{Architecture}

The predictor takes up to 20 observed camera-to-world poses and their timestamps. We represent each pose relative to the latest observation and augment it with finite-difference motion and relative time. A two-layer Transformer encoder with width 64 and four attention heads summarizes this history in its final token. For each future timestamp, a shared MLP uses the summary and encoded time offset to predict translational and angular velocities. We multiply these velocities by the time offset, map the resulting rotation vector to $\mathrm{SO}(3)$, and compose the relative transform with the latest observed pose. The model therefore predicts the next three poses independently and refreshes them as new observations arrive. \Cref{fig:camera-predictor-architecture} illustrates the architecture.

For RF block size $B=2$, each of the three speculative blocks contains two latents, so the predictor forecasts six poses. This variant uses the same query-based design and training set as the three-pose model, but has a four-layer, width-128 Transformer and is trained to refresh its remaining predictions after two new ground-truth poses arrive.

\paragraph{Training dataset}

We train the camera predictor on 44,737 trajectories from the SolarWM~\cite{huang2026solarwmopendatascalable} training corpus, as reported in the manuscript. Each cached trajectory contains 39 camera-to-world poses sampled at the video model's latent timestamps. We sample histories of 1--20 observed poses and supervise predictions one, two, and three latent steps ahead. Half of the windows begin at the start of a clip; the remainder are sampled along the trajectory. We also train the model to refresh its predictions when the next ground-truth pose arrives. The training and validation splits are disjoint by source family, and we use the validation split for checkpoint selection.

\paragraph{Training loss}

For each prediction at lead $h$, we combine normalized camera-center and geodesic rotation errors:
\begin{equation}
\ell_h(\hat C,C)
=
\frac{\|\hat{\mathbf p}-\mathbf p\|_2}{s_{\mathrm{trans}}(h)}
+
\frac{d_{\mathrm{SO}(3)}(\hat R,R)}{s_{\mathrm{rot}}(h)},
\end{equation}
where $C=(R,\mathbf p)$, and the normalization factors are the mean errors of the hold-last baseline at lead $h$ on the training split. For the three-pose predictor, we assign equal total weight to the initial forecast and the two predictions refreshed after the first ground-truth pose arrives:
\begin{align}
\mathcal L_{\mathrm{sup}}
&= \frac{1}{6}\sum_{j=1}^{3}\ell_j(\hat C_j,C_j)
 + \frac{1}{4}\sum_{j=2}^{3}\ell_{j-1}(\hat C_j^{+},C_j),\\
\mathcal L
&= \mathcal L_{\mathrm{sup}}
 + 0.02\,\mathcal L_{\mathrm{obs}}
 + 0.02\,\mathcal L_{\mathrm{syn}}.
\end{align}
Here, $\hat C_j^{+}$ predicts the same pose at a shorter lead. Both consistency losses align refreshed predictions with stopped-gradient initial predictions. The observed-arrival term $\mathcal L_{\mathrm{obs}}$ weights consistency according to the agreement between the arriving pose and its initial prediction, whereas the synthetic-arrival term $\mathcal L_{\mathrm{syn}}$ uses the initial prediction itself as the arriving pose.

Let $\hat C_{1:3}=f_\phi(H)$ be the initial forecast from observed
history $H$. After pose $C_1$ arrives, let
$\hat C^+_{2:3}=f_\phi(H\oplus C_1)$ be the refreshed forecast.
For a synthetic arrival, define
$\hat C^{\rm syn}_{2:3}
=f_\phi(H\oplus\operatorname{sg}(\hat C_1))$, where
$\operatorname{sg}$ stops gradients. The consistency terms are
\begin{align}
\mathcal L_{\rm obs}
&=\frac{w_{\rm obs}(\hat C_1,C_1)}{2}
  \sum_{j=2}^{3}
  \ell_{j-1}\!\left(\hat C_j^+,
                    \operatorname{sg}(\hat C_j)\right),\\
\mathcal L_{\rm syn}
&=\frac{1}{2}\sum_{j=2}^{3}
  \ell_{j-1}\!\left(\hat C_j^{\rm syn},
                    \operatorname{sg}(\hat C_j)\right).
\end{align}

\paragraph{Training}

We train the three-pose camera predictor from scratch for 12,000 updates with a batch size of 256. We optimize the hidden weight matrices with Muon and the remaining parameters with AdamW, using initial learning rates of $10^{-3}$ and $10^{-4}$, respectively, and weight decay of $0.01$ for both optimizers. Cosine annealing reduces each learning rate to one tenth of its initial value. Given 1--20 observed poses, the model predicts the next three latent poses and refreshes the remaining two predictions when one new ground-truth pose arrives. We evaluate the model every 1,000 updates and select the checkpoint with the lowest normalized error on the held-out validation split.

\subsection{Evaluation}

\paragraph{Evaluation protocol}

We evaluate predictions from the first 15 seconds of each clip across 250 held-out scenes. Rotation error is the geodesic distance on $\mathrm{SO}(3)$, measured in degrees, and translation error is the Euclidean distance between camera centers in ground-truth camera units. Neither metric applies pose alignment or scale fitting. We first average errors within each scene and then weight all scenes equally. Of the 250 test scenes, 222 satisfy the native SolarWM camera guard~\cite{huang2026solarwmopendatascalable}. The remaining 28 exceed its translation limit and appear only in a separately labeled relaxed-guard diagnostic; these scenes do not represent supported native rollouts.

\begin{figure*}
    \centering
    \includegraphics[width=\linewidth]{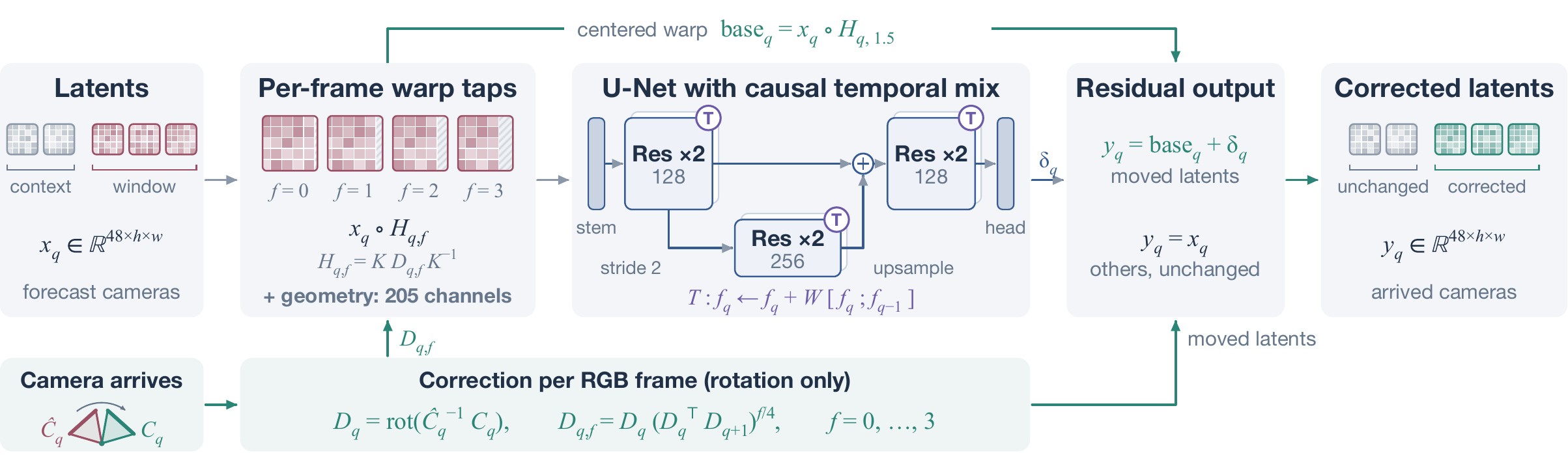}
    \caption{\textbf{Latent warp emulator.}
    When the camera $C_q$ arrives, it differs from the forecast $\hat{C}_q$ by a rotation $D_q$, which we spread over the latent's four RGB frames as $D_{q,f}$.
    Each latent $x_q$ is warped once per frame by the infinite homography $H_{q,f}=KD_{q,f}K^{-1}$.
    The four warps and the warp geometry pass through a two-level U-Net with a causal temporal mix (T) at every level.
    Its output $\delta_q$ is added to the centered warp $\mathrm{base}_q$, and latents whose camera did not move are returned unchanged.}
    \label{fig:warp-emulator-architecture}
\end{figure*}

\begin{table}[t]
\centering
\footnotesize
\setlength{\tabcolsep}{3pt}
\caption{Camera prediction errors averaged equally across 250 test scenes, including 28 evaluated with a relaxed camera guard. Each cell reports the mean and 95\% scene-bootstrap confidence interval.}
\label{tab:camera_overall}
\begingroup
\renewcommand{\arraystretch}{1.35}
\begin{tabular*}{\columnwidth}{@{\extracolsep{\fill}}lcc@{}}
\toprule
Method & Rot. ($^\circ$) $\downarrow$ & Trans. $\downarrow$ \\
\midrule
Hold-last
    & \predci{3.975}{3.571,\,4.392}
    & \predci{0.7423}{0.6566,\,0.8333} \\
Last-two linear
    & \predci{3.280}{2.809,\,3.759}
    & \predci{0.6237}{0.4886,\,0.7762} \\
Last-four linear
    & \predci{3.172}{2.715,\,3.640}
    & \predci{0.4869}{0.3878,\,0.5998} \\
Velocity blend
    & \predci{3.086}{2.645,\,3.528}
    & \predci{0.5248}{0.4152,\,0.6481} \\
Last-three quadratic
    & \predci{6.994}{5.983,\,8.048}
    & \predci{1.5974}{1.2286,\,2.0137} \\
\midrule
\textbf{Learned (Ours)}
    & \predci{\textbf{2.271}}{1.943,\,2.612}
    & \predci{\textbf{0.3646}}{0.2898,\,0.4482} \\
\bottomrule
\end{tabular*}
\endgroup
\end{table}

\paragraph{Camera prediction accuracy.}

Across the 250 test scenes in \cref{tab:camera_overall}, the learned predictor attains the lowest mean rotation and translation errors. Relative to velocity blending, it reduces rotation error from $3.086^\circ$ to $2.271^\circ$ (26.4\%). Relative to the last-four linear fit, it reduces camera-center error from $0.4869$ to $0.3646$ (25.1\%). The corresponding 95\% scene-bootstrap confidence intervals are $[1.943^\circ, 2.612^\circ]$ and $[0.2898, 0.4482]$, respectively. These aggregate results include 28 scenes evaluated with the relaxed camera guard.

As shown in \cref{tab:camera_prediction_by_lead}, the shared three-pose predictor also attains the lowest mean rotation and translation errors at every prediction lead. From lead 1 to lead 3, its rotation error increases from $1.225^\circ$ to $3.368^\circ$, while its translation error increases from $0.2408$ to $0.4897$. Even at lead 3, it reduces mean rotation error by 27.5\% relative to velocity blending and mean translation error by 27.6\% relative to the last-four linear fit, the strongest heuristic for each respective metric.

\paragraph{Extension to RF-B2.}

Our RF-B2 extension forecasts the next six camera poses. As reported in the main paper, the full RF-B2 system---not the standalone camera predictor---has rollout camera errors of $5.556^\circ$ for rotation and $1.3831$ for translation. The longer prediction horizon introduces greater uncertainty and therefore typically requires larger corrections during inference. These larger corrections can further degrade visual quality and camera accuracy.

\section{Learned Neural Warping Details}
\label{sec:neural-warp-training}

\subsection{Our neural warping model}

\paragraph{Emulator architecture.}

As illustrated in \cref{fig:warp-emulator-architecture}, our rotation-only warp emulator approximates per-frame RGB warping followed by causal VAE re-encoding, but operates directly in latent space. The emulator is a two-level residual 2D U-Net with a base width of 128 channels. It processes sequences of at most three clean latents in total, allowing each corrected latent to use up to two predecessors as causal context. For each latent, its inputs include four analytic warp samples, one at each represented RGB-frame timestamp, together with displacement fields, visibility masks, and a correction flag. At each resolution, a causal mixer combines features from the current and preceding latents through a $1\times1$ projection. A zero-initialized head predicts a residual relative to an analytic warp evaluated at the temporal center of the four frames. Latents outside the correction window pass through unchanged.

\paragraph{Training data curation.}

We construct the emulator dataset from 9,638 source clips by replaying the RF-B1 camera-arrival schedule with a frozen camera forecaster. As camera poses arrive, we collect the resulting rotation corrections over windows of one to three consecutive latents, preserving the temporal structure encountered at inference. To cover both small adjustments and larger viewpoint changes, we generate two example sets from the same clips, with nominal rotation bands of $0.1^\circ$--$10^\circ$ and $10^\circ$--$40^\circ$. These bands contain 231,312 and 77,104 correction examples, respectively, and are sampled in a $3{:}1$ ratio during initial training. We split the data by source family, placing every window and both angle-band versions from a family in the same split. For supervision, we warp the source RGB frames and re-encode them with the frozen causal VAE while preserving the preceding, unwarped context. The loss includes only corrected latent cells with valid source coverage in all four corresponding RGB frames.
For latent \(q\), let \(D_q=R_{\mathrm{old},q}^{\top}R_{\mathrm{new},q}\) denote the rotation that maps rays from the updated camera to the old camera. We anchor the latent's camera at the timestamp of its first represented RGB frame and distribute the correction over its four represented frame timestamps. For \(f=0,1,2,3\), we assign
\[
D_{q,f}
= D_q\bigl(D_q^{\top}D_{q+1}\bigr)^{f/4},
\]
where the matrix power interpolates along the shortest path in \(\mathrm{SO}(3)\). The four represented RGB-frame timestamps, at indices \(4q-3+f\), therefore receive interpolation fractions \(0,\frac14,\frac12,\frac34\). If the next latent is not corrected, we set \(D_{q+1}=D_q\), so the correction remains constant across the four timestamps. Uncorrected latents use identity rotations.

\paragraph{Training objective.}

We train the emulator to match target latents obtained by warping the source RGB frames and re-encoding them with the frozen causal VAE while retaining the preceding unwarped context. Let $\hat z_{q,u}$ and $z^\star_{q,u}$ denote the predicted and target latent vectors, respectively, at spatial cell $u$ of latent $q$, and let $C$ denote the number of latent channels. We minimize

\begin{equation}
\mathcal{L}_{\mathrm{warp}} =
\frac{\sum_{q,u} m_{q,u}
      \|\hat z_{q,u}-z^\star_{q,u}\|_2^2}
     {\max\!\left(1,\, C\sum_{q,u}m_{q,u}\right)}.
\end{equation}

The binary mask $m_{q,u}$ selects cells within the correction window that have valid source coverage in all four corresponding RGB frames. Supervision is thus restricted to regions supported by the source view; newly exposed regions are synthesized during denoising.

\begin{figure*}
    \centering
    \includegraphics[width=\linewidth]{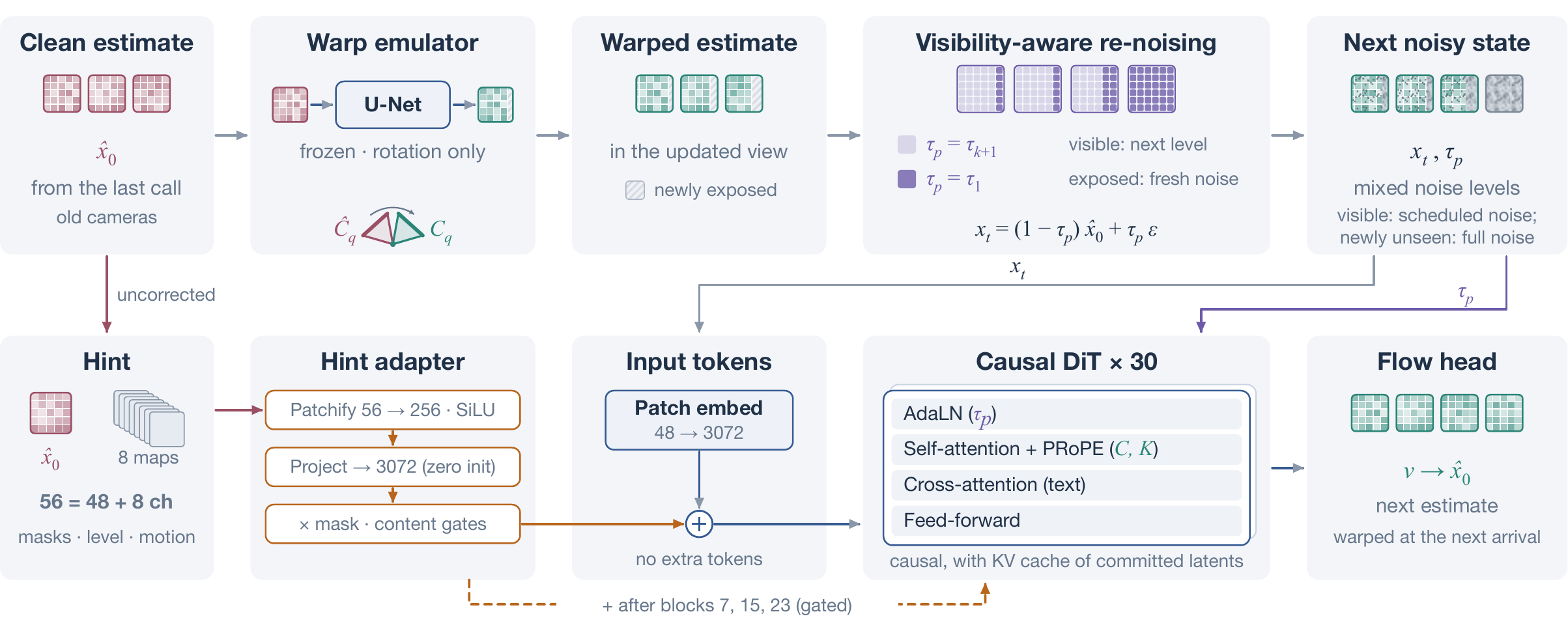}
\caption{\textbf{Late-arrival sampler update and denoiser.}
\emph{Top:} between denoising calls, the frozen emulator warps the previous clean estimate $\hat{x}_0$ to the updated cameras.
Visible tokens are re-noised to the next scheduled level $\tau_{k+1}$.
Newly unseen tokens restart at $\tau_1$, the full-noise level, so the next state $x_t$ carries per-token levels $\tau_p$.
\emph{Bottom:} the uncorrected $\hat{x}_0$ and eight feature maps form a 56-channel hint.
A trainable, zero-initialized adapter adds the hint to the patch embeddings of $x_t$, gated by the masks and by the token content, and again after blocks 7, 15, and 23.
The causal DiT conditions on $\tau_p$ through AdaLN and on cameras through PRoPE.}
    \label{fig:emuguide-denoiser-architecture}
\end{figure*}

\paragraph{Training.}

We train the emulator from scratch for 80,000 updates with a global batch size of 64, sampling low- and high-angle examples in a $3{:}1$ ratio. We optimize hidden convolution weights with Muon and all remaining parameters with AdamW. Their respective peak learning rates are $5\times10^{-4}$ and $2\times10^{-5}$, with 500 warm-up steps followed by cosine decay. We then continue training for 40,000 updates on an equal mixture of earlier and regenerated RF-B1 examples, preserving the $3{:}1$ angle ratio within the regenerated half. During this continuation, we retain both optimizer states and hold their learning rates at $5\times10^{-5}$ and $2\times10^{-6}$, respectively. We select the checkpoint at update 119,000 using held-out validation.

\paragraph{Inference.}

When a camera update changes the poses of active latents, the frozen emulator warps the current clean estimates; it does not warp the noisy diffusion state. The corrected clean estimates are then re-noised: visible regions advance to the scheduled noise level, whereas newly exposed regions receive fresh Gaussian noise. The resulting noisy state is passed to the next denoising step, which also receives the updated full camera pose and the saved unwarped clean estimate through the hint adapter.

\paragraph{Scope of geometric correction.}

The emulator's geometric correction is strictly rotation-only: it applies infinite-homography warping and does not model translation-induced parallax. The denoiser instead learns to address residual appearance and parallax errors using the updated full camera pose and the unwarped clean-estimate hint. \Cref{tab:correction_bands,tab:translation_correction_bands} evaluate the full correction pipeline across rotation and translation magnitudes, respectively. Large translations near foreground objects remain challenging, particularly when corrections are large (\cref{fig:large-correction-artifacts}).

\section{Camera-Aware DMD Post-Training Details}
\label{sec:camera-aware-dmd}

\subsection{Modified Denoiser}
\label{sec:modified-denoiser}

We initialize the student from SolarWM's pretrained Stage-2 denoiser, keeping its causal video-transformer backbone, including latent patch embedding, camera-conditioned self-attention, text cross-attention, feed-forward blocks, and flow-prediction head. We modify the conditioning mechanism to support continued denoising after late camera updates. The camera predictor and rotation emulator remain frozen and operate outside the student denoiser.

As shown in \cref{fig:emuguide-denoiser-architecture}, when a new camera pose arrives, the frozen warp emulator corrects the preceding clean estimate $\hat{x}_0$ using the updated camera trajectory. The sampler then re-noises visible regions to the next scheduled diffusion level and fills newly exposed regions with fresh Gaussian noise. Consequently, tokens within one denoising call can have different noise levels. We therefore replace the shared timestep condition with a patch-wise map: each token, corresponding to a $2\times2$ latent-cell patch, receives its own diffusion noise level, and restarted tokens use the full-noise level. Here, timestep denotes diffusion noise level rather than video time.

The reported denoiser uses a 56-channel hint comprising the \emph{uncorrected} (unwarped) clean estimate from the preceding call and eight auxiliary feature maps. These maps encode hint presence, visibility, changed-camera regions, correction uncertainty, camera motion, and noise-level information. A trainable, zero-initialized adapter projects the hint to the transformer width and injects it at the input patch embeddings and after transformer blocks 7, 15, and 23. The corrected, re-noised latent remains the main denoising state, while the uncorrected estimate provides separate contextual guidance. Conditioned on the updated cameras and patch-wise timesteps, the transformer predicts the next flow, from which the sampler obtains a new clean estimate.

\subsection{Modified DMD objective}

\paragraph{Native objective.}
Camera-aware DMD changes the student rollout and its conditioning while retaining the native DMD training objective~\cite{yin2024one}. Let
$x_0=G_\theta(z,c_{\mathrm{roll}})$ denote a clean latent selected from a student rollout. At a sampled noise level $\tau$, native DMD perturbs it to $x_\tau$ and evaluates a frozen teacher score model and a learned fake-score critic. In score notation, the approximate reverse-KL student gradient is
\begin{equation}
\begin{aligned}
\nabla_\theta \mathcal{L}_{\mathrm{DMD}}
\approx \mathbb{E}_{\tau,\epsilon}\Big[
&w(\tau)\big(
s_{\mathrm{fake}}(x_\tau,\tau,c_{\mathrm{score}})\\
&\quad -s_{\mathrm{teacher}}(x_\tau,\tau,c_{\mathrm{score}})
\big)^{\!\top}
\frac{\partial x_0}{\partial\theta}
\Big].
\end{aligned}
\end{equation}
The weighting $w(\tau)$ and the conversion from model predictions to scores are unchanged from the native Stage-2 implementation. This equation summarizes the resulting gradient rather than introducing an additional scalar loss. The critic learns the score of current student samples, while the teacher remains frozen.

\paragraph{Late-arrival rollout and replay.}
The student rollout follows the same predict--correct schedule used at inference. For an SF-$K{=}4$ block, the four latents remain together for four denoising calls. The first call uses the first arrived ground-truth pose and forecasts the other three. Before each subsequent call, newly arrived poses replace their forecasts, the remaining forecasts are refreshed using only arrived ground-truth history, and the frozen emulator corrects clean estimates whose target rotations changed. The corrected estimates are then visibility-aware re-noised. By the fourth call, all four ground-truth poses are available and the outputs are committed.

One of the four calls is sampled for DMD scoring. We record its input latent state, camera assignment, hint features, and patch-wise timestep map, then replay that call differentiably for the student update. The final call still supplies the committed autoregressive state, irrespective of which call is selected for scoring. RF uses the same record-and-replay principle within its moving denoising window.
Preceding rollout states are detached; gradients pass through the replayed
selected call, while the full rollout determines the states and cameras
encountered by that call.

\paragraph{Rollout cameras versus scoring cameras.}
\begin{table*}[t]
\centering
\caption{Visual quality on the common 250-case test set. CLIP and VBench scores are reported with 95\% case-bootstrap confidence intervals (10,000 resamples).}
\label{tab:visual_metrics_250_ci}
\scriptsize
\setlength{\tabcolsep}{2pt}
\newcommand{\vqci}[3]{\shortstack{#1\\[-1pt]{\tiny[#2,#3]}}}
\resizebox{\textwidth}{!}{%
\begin{tabular}{lcccccccccc}
\toprule
& \multicolumn{2}{c}{CLIP~\cite{radford2021learning} $\uparrow$}
& \multicolumn{2}{c}{Distribution $\downarrow$}
& \multicolumn{6}{c}{VBench~\cite{huang2024vbench} $\uparrow$} \\
\cmidrule(lr){2-3}\cmidrule(lr){4-5}\cmidrule(lr){6-11}
\multirow{2}{*}{Method}
& \multirow{2}{*}{CLIP-T}
& \multirow{2}{*}{CLIP-F}
& \multirow{2}{*}{FID~\cite{fid}}
& \multirow{2}{*}{FVD~\cite{unterthiner2019accurategenerativemodelsvideo}}
& Aesthetic & Imaging & Temporal & Motion & Subject & Background \\
& & & & &
Quality & Quality & Flickering & Smoothness & Consistency & Consistency \\
\midrule
SF-K3, Frozen, GT camera
& \vqci{26.629}{26.131}{27.110}
& \vqci{97.767}{97.604}{97.929}
& 26.990 & 252.956
& \vqci{0.5131}{0.5042}{0.5220}
& \vqci{0.6644}{0.6476}{0.6803}
& \vqci{0.9437}{0.9404}{0.9471}
& \vqci{0.9718}{0.9700}{0.9736}
& \vqci{0.8268}{0.8172}{0.8361}
& \vqci{0.9032}{0.8993}{0.9068} \\
\midrule
SF-K4, Baseline, GT camera
& \vqci{27.022}{26.521}{27.508}
& \vqci{97.637}{97.449}{97.822}
& 25.185 & 226.493
& \vqci{0.5144}{0.5053}{0.5235}
& \vqci{0.6783}{0.6638}{0.6919}
& \vqci{0.9379}{0.9341}{0.9416}
& \vqci{0.9714}{0.9691}{0.9737}
& \vqci{0.8303}{0.8203}{0.8402}
& \vqci{0.9028}{0.8987}{0.9068} \\
SF-K4, Baseline, Late camera
& \vqci{27.151}{26.664}{27.623}
& \vqci{97.842}{97.663}{98.015}
& 25.238 & 244.800
& \vqci{0.5184}{0.5092}{0.5275}
& \vqci{0.6876}{0.6733}{0.7011}
& \vqci{0.9425}{0.9389}{0.9459}
& \vqci{0.9739}{0.9717}{0.9759}
& \vqci{0.8419}{0.8318}{0.8516}
& \vqci{0.9058}{0.9017}{0.9097} \\
\textbf{SF-K4, Our full, Late camera}
& \vqci{27.483}{26.970}{27.971}
& \vqci{97.711}{97.524}{97.891}
& 25.204 & 230.282
& \vqci{0.5193}{0.5101}{0.5285}
& \vqci{0.6837}{0.6697}{0.6973}
& \vqci{0.9393}{0.9359}{0.9427}
& \vqci{0.9698}{0.9677}{0.9718}
& \vqci{0.8352}{0.8249}{0.8452}
& \vqci{0.9030}{0.8990}{0.9068} \\
\midrule
RF-B1, Baseline, GT camera
& \vqci{27.139}{26.658}{27.613}
& \vqci{97.737}{97.556}{97.918}
& 28.843 & 324.487
& \vqci{0.5219}{0.5129}{0.5308}
& \vqci{0.6760}{0.6600}{0.6914}
& \vqci{0.9353}{0.9315}{0.9391}
& \vqci{0.9685}{0.9663}{0.9707}
& \vqci{0.8233}{0.8136}{0.8326}
& \vqci{0.8962}{0.8923}{0.9000} \\
RF-B1, Baseline, Late camera
& \vqci{27.272}{26.796}{27.740}
& \vqci{97.916}{97.734}{98.089}
& 29.536 & 343.259
& \vqci{0.5243}{0.5150}{0.5334}
& \vqci{0.6802}{0.6644}{0.6951}
& \vqci{0.9396}{0.9355}{0.9436}
& \vqci{0.9696}{0.9669}{0.9722}
& \vqci{0.8295}{0.8195}{0.8390}
& \vqci{0.8960}{0.8921}{0.8999} \\
\textbf{RF-B1, Our full, Late camera}
& \vqci{26.808}{26.314}{27.283}
& \vqci{97.309}{97.099}{97.510}
& 27.407 & 249.079
& \vqci{0.5088}{0.4999}{0.5175}
& \vqci{0.6489}{0.6324}{0.6645}
& \vqci{0.9447}{0.9412}{0.9480}
& \vqci{0.9683}{0.9658}{0.9706}
& \vqci{0.8206}{0.8104}{0.8304}
& \vqci{0.8979}{0.8941}{0.9015} \\
\bottomrule
\end{tabular}%
}
\end{table*}

The rollout condition $c_{\mathrm{roll}}$ is the complete per-latent camera assignment supplied to the student at the selected call. The scoring condition $c_{\mathrm{score}}$, chosen independently for the teacher and critic, is another complete camera assignment:
\begin{itemize}
    \item \emph{score=GT} conditions both score models on the corresponding ground-truth camera for every latent, even when the selected student call used forecast cameras;
    \item \emph{score=actual} conditions both score models on the exact camera assignment used by the selected student call, which may contain both arrived ground-truth poses and forecasts.
\end{itemize}
Neither choice changes the student's rollout policy. In particular, \emph{score=GT} is distinct from an all-GT rollout control, which supplies ground-truth cameras directly to the student at every call. The full models reported in the main results use \emph{score=actual} for SF-$K{=}4$ and \emph{score=GT} for RF-$B{=}1$.

\paragraph{Patch-wise timestep conditioning.}
After a camera correction, poorly covered regions are restarted at the highest noise level, while visible regions advance to the next scheduled level. The timestep is therefore a map $\tau_{i,p}$ over latent $i$ and $2\times2$ latent-cell patch $p$, rather than one scalar for the whole block. The same map is supplied to the student and used when converting its prediction to a clean estimate; differentiable replay restores it exactly. The student also receives the unwarped clean estimate together with visibility, motion, uncertainty, and noise-level features through the hint adapter.

\paragraph{Optimized and frozen modules.}

DMD updates the student generator and hint adapter, while the native fake-score objective updates the critic. The teacher, camera predictor, and rotation emulator remain frozen and are not involved in critic optimization. The implementation interleaves five critic updates per student update. The reported 1,000-outer-iteration run records 199 student updates at the step-1000 checkpoint (\texttt{student\_step=199}), consistent with the implementation details in the main paper. Full resume checkpoints are saved every 100 outer iterations.

\begin{figure}[t]
    \centering
    \includegraphics[width=\linewidth]{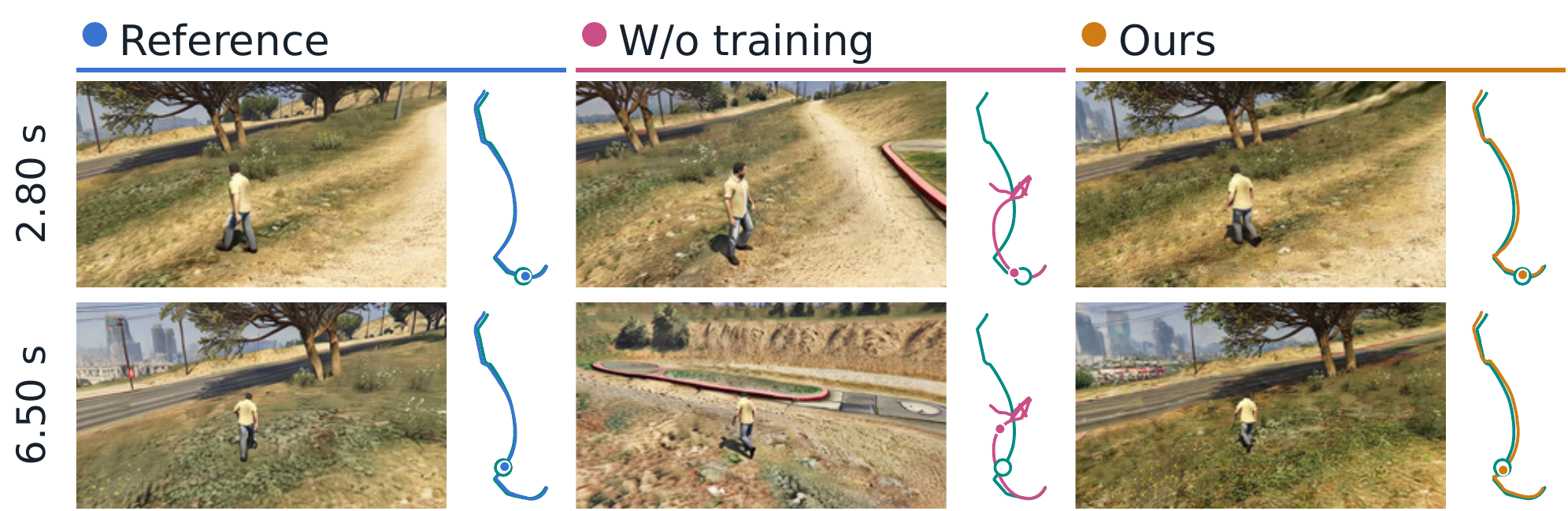}
    \caption{\textbf{Predict-then-correct camera conditioning requires fine-tuning.} Given the same starting frame and input camera trajectory, directly applying our predict-then-correct scheme to a pretrained model leads to inaccurate camera motion and degraded visual quality. Our full fine-tuning can largely fix both issues.}
    \label{fig:training-important}
\end{figure}

\section{Additional Evaluation Results}

\subsection{Evaluation protocols}

\paragraph{FID and FVD evaluation protocol.}
For each of the 250 held-out cases, we compare the generated clip with its matching real source clip. We exclude frame~0 because it is copied from the ground-truth clip as an anchor. From the remaining generated frames, we select 16 evenly spaced frames and use the same temporal indices in the corresponding real clip. Real frames are processed with SolarWM's cover-resize and center-crop transform. For FID, we extract Inception-v3 pool3 features from all selected frames, giving 4,000 generated and 4,000 real frame features, and compute one Fréchet distance between these two aggregate feature distributions rather than averaging per-case FID values. For FVD, we extract one embedding from each 16-frame sequence using the pinned I3D video feature extractor, giving 250 generated and 250 real video embeddings, and compute one Fréchet distance between the resulting video-feature distributions.

\begin{table}[t]
\centering
\footnotesize
\caption{ViPE~\cite{huang2025vipe} camera trajectory accuracy.
Values are equal-scene means with scene-level paired-bootstrap
95\% confidence intervals (20,000 resamples). Lower is better.}
\setlength{\tabcolsep}{2pt}
\begin{tabular*}{\columnwidth}{@{\extracolsep{\fill}}p{0.44\columnwidth}cc@{}}
\toprule
Method & Rotation ($^\circ$) $\downarrow$ & Translation $\downarrow$ \\
\midrule
\multicolumn{3}{@{}l}{\textit{SF-K3}} \\
Frozen, GT camera
 & \shortstack{4.715\\[-1pt]{\scriptsize $[3.837,\,5.709]$}}
 & \shortstack{1.0765\\[-1pt]{\scriptsize $[0.8297,\,1.3746]$}} \\
\midrule
\multicolumn{3}{@{}l}{\textit{SF-K4}} \\
Frozen, Late camera
 & \shortstack{7.922\\[-1pt]{\scriptsize $[6.725,\,9.190]$}}
 & \shortstack{1.2777\\[-1pt]{\scriptsize $[1.0395,\,1.5440]$}} \\
Frozen, + Our warp
 & \shortstack{4.536\\[-1pt]{\scriptsize $[3.619,\,5.540]$}}
 & \shortstack{1.1870\\[-1pt]{\scriptsize $[0.9507,\,1.4557]$}} \\
Baseline, Late camera
 & \shortstack{7.202\\[-1pt]{\scriptsize $[6.156,\,8.362]$}}
 & \shortstack{1.2501\\[-1pt]{\scriptsize $[0.9870,\,1.5583]$}} \\
Baseline, + Our warp
 & \shortstack{4.392\\[-1pt]{\scriptsize $[3.507,\,5.415]$}}
 & \shortstack{1.1465\\[-1pt]{\scriptsize $[0.8989,\,1.4398]$}} \\
\textbf{Our full}
 & \shortstack{\textbf{4.139}\\[-1pt]{\scriptsize $[3.263,\,5.158]$}}
 & \shortstack{\textbf{1.0601}\\[-1pt]{\scriptsize $[0.8062,\,1.3669]$}} \\
\midrule
\multicolumn{3}{@{}l}{\textit{RF-B1}} \\
Frozen, Late camera
 & \shortstack{9.910\\[-1pt]{\scriptsize $[8.472,\,11.423]$}}
 & \shortstack{1.5758\\[-1pt]{\scriptsize $[1.3027,\,1.8762]$}} \\
Frozen, + Our warp
 & \shortstack{7.123\\[-1pt]{\scriptsize $[5.776,\,8.565]$}}
 & \shortstack{1.6276\\[-1pt]{\scriptsize $[1.3059,\,2.0111]$}} \\
Baseline, Late camera
 & \shortstack{8.663\\[-1pt]{\scriptsize $[7.423,\,9.994]$}}
 & \shortstack{1.3666\\[-1pt]{\scriptsize $[1.1126,\,1.6561]$}} \\
Baseline, + Our warp
 & \shortstack{5.174\\[-1pt]{\scriptsize $[4.174,\,6.265]$}}
 & \shortstack{1.3722\\[-1pt]{\scriptsize $[1.1048,\,1.6783]$}} \\
\textbf{Our full}
 & \shortstack{\textbf{4.676}\\[-1pt]{\scriptsize $[3.796,\,5.644]$}}
 & \shortstack{\textbf{1.1862}\\[-1pt]{\scriptsize $[0.9284,\,1.4853]$}} \\
\bottomrule
\end{tabular*}

\vspace{2pt}
\label{tab:camera-accuracy-ci}
\end{table}

\subsection{Aggregate Metrics and Uncertainty}

\paragraph{Camera trajectory accuracy.}
We report camera trajectory accuracy with 95\% confidence intervals in \cref{tab:camera-accuracy-ci}. Our full method reduces mean rotation error from $7.202^\circ$ to $4.139^\circ$ for SF-K4 (95\% CIs: $[6.156,8.362]$ and $[3.263,5.158]$), and from $8.663^\circ$ to $4.676^\circ$ for RF-B1 (CIs: $[7.423,9.994]$ and $[3.796,5.644]$). The rotation confidence intervals do not overlap in either comparison. Translation ATE also improves, from 1.2501 to 1.0601 for SF-K4 and from 1.3666 to 1.1862 for RF-B1, although their intervals overlap. Adding warping alone reduces rotation error to $4.392^\circ$ and $5.174^\circ$, respectively, with confidence intervals overlapping those of our full method. These results demonstrate the benefit of the full correction pipeline over late-camera generation, while the additional improvement beyond warping requires a paired comparison.

\paragraph{Visual quality.}
We report visual quality with with 95\% confidence intervals \cref{tab:visual_metrics_250_ci}.
For SF-K4, our full method improves CLIP-T from 27.151 to 27.483 over the late-camera baseline, with a paired difference of $+0.332$ (95\% CI: $[+0.163,+0.505]$). Aesthetic and imaging quality show no clear differences, as their confidence intervals include zero, while temporal flickering, motion smoothness, and subject consistency decrease slightly. For RF-B1, our full method achieves lower FID (27.407 vs. 29.536) and FVD (249.079 vs. 343.259), although confidence intervals are not available for these distribution-level metrics. Imaging quality decreases by $0.0312$ (paired 95\% CI: $[-0.0389,-0.0238]$), while temporal flickering improves by $0.0050$ (CI: $[+0.0027,+0.0073]$). These results show that improved camera accuracy does not necessarily lead to uniform gains or losses across visual quality metrics, while our method maintains comparable overall visual quality to the frozen baseline (SF-K3, Frozen).

\begin{table*}[t]
\centering
\footnotesize
\caption{Results grouped by the 95th-percentile camera rotation correction magnitude over the first 15 seconds.}
\label{tab:correction_bands}
\begin{tabular}{@{}lrlrrrr@{}}
\toprule
Correction & $N$ & Method & Rot. error $\downarrow$ &
Trans. ATE $\downarrow$ & FID $\downarrow$ & FVD $\downarrow$ \\
\midrule
$0$--$1^\circ$ & 42 & SF-K3, Pretrained, GT Camera
    & 1.263 & 0.356 & 60.37 & 714.35 \\
 & & SF-K4, Fine-tuned, Our full
    & \textbf{1.170} & \textbf{0.316} & \textbf{58.37} & \textbf{675.53} \\
 & & RF-B1: Fine-tuned, Our full
    & 1.794 & 0.355 & 63.97 & 803.15 \\
\midrule
$1$--$3^\circ$ & 75 & SF-K3, Pretrained, GT Camera
    & 2.234 & 0.831 & 52.25 & 622.66 \\
 & & SF-K4, Fine-tuned, Our full
    & 2.091 & \textbf{0.768} & \textbf{48.99} & \textbf{590.27} \\
 & & RF-B1: Fine-tuned, Our full
    & \textbf{1.743} & 0.815 & 52.37 & 597.20 \\
\midrule
$3$--$10^\circ$ & 96 & SF-K3, Pretrained, GT Camera
    & 4.007 & 0.970 & 51.01 & 550.21 \\
 & & SF-K4, Fine-tuned, Our full
    & \textbf{3.160} & \textbf{0.950} & \textbf{48.98} & \textbf{530.58} \\
 & & RF-B1: Fine-tuned, Our full
    & 3.829 & 1.090 & 51.67 & 549.34 \\
\midrule
$\geq 10^\circ$ & 37 & SF-K3, Pretrained, GT Camera
    & 15.500 & \textbf{2.606} & 98.70 & 690.58 \\
 & & SF-K4, Fine-tuned, Our full
    & \textbf{14.202} & 2.675 & \textbf{93.67} & 588.48 \\
 & & RF-B1: Fine-tuned, Our full
    & 16.092 & 3.135 & 99.86 & \textbf{585.83} \\
\bottomrule
\end{tabular}
\end{table*}

\begin{table*}[t]
\centering
\footnotesize
\caption{Results grouped by the 95th-percentile camera translation correction magnitude over the first 15 seconds.}
\label{tab:translation_correction_bands}
\begin{tabular}{@{}lrlrrrr@{}}
\toprule
Correction & $N$ & Method & Rot. error $\downarrow$ &
Trans. ATE $\downarrow$ & FID $\downarrow$ & FVD $\downarrow$ \\
\midrule
$[0,0.1)$ & 40 & SF-K3, Pretrained, GT Camera
    & 1.548 & 0.169 & 67.13 & 766.23 \\
 & & SF-K4, Fine-tuned, Our full
    & \textbf{1.189} & \textbf{0.109} & \textbf{61.97} & \textbf{675.26} \\
 & & RF-B1, Fine-tuned, Our full
    & 1.450 & 0.149 & 67.78 & 786.17 \\
\midrule
$[0.1,0.3)$ & 69 & SF-K3, Pretrained, GT Camera
    & 2.261 & 0.440 & 54.25 & 619.52 \\
 & & SF-K4, Fine-tuned, Our full
    & \textbf{2.120} & \textbf{0.317} & \textbf{51.25} & \textbf{564.48} \\
 & & RF-B1, Fine-tuned, Our full
    & 2.657 & 0.493 & 54.69 & 577.64 \\
\midrule
$[0.3,1.0)$ & 102 & SF-K3, Pretrained, GT Camera
    & 6.012 & \textbf{0.885} & 50.07 & 490.92 \\
 & & SF-K4, Fine-tuned, Our full
    & \textbf{5.444} & 0.941 & \textbf{48.63} & \textbf{466.22} \\
 & & RF-B1, Fine-tuned, Our full
    & 6.528 & 1.064 & 52.81 & 495.58 \\
\midrule
$[1.0,\infty)$ & 39 & SF-K3, Pretrained, GT Camera
    & 8.914 & 3.932 & 84.23 & 964.29 \\
 & & SF-K4, Fine-tuned, Our full
    & 7.324 & \textbf{3.877} & \textbf{78.12} & 927.57 \\
 & & RF-B1, Fine-tuned, Our full
    & \textbf{6.712} & 3.923 & 82.69 & \textbf{919.54} \\
\bottomrule
\end{tabular}
\end{table*}

\subsection{Robustness to Camera-Correction Magnitude}

\paragraph{Robustness to correction magnitude.}

\Cref{tab:correction_bands} groups the 250 test cases by the required rotation correction. SF-K4 generally achieves better camera accuracy and visual quality than the SF-K3 baseline across all correction ranges. Cases requiring corrections above $10^\circ$ are more challenging, with substantially higher rotation errors for all methods. Even in this range, SF-K4 achieves lower rotation error, FID, and FVD than the baseline, although its translation ATE is slightly higher.

\Cref{tab:translation_correction_bands} groups cases by the required translation correction. SF-K4 generally improves rotation accuracy, FID, and FVD across all ranges, while translation ATE shows mixed results. For the largest corrections, SF-K4 and RF-B1 achieve slightly lower translation ATE than the baseline (3.877 and 3.923 versus 3.932). These results suggest that our full pipeline can handle some translation-induced parallax through the denoiser and hint conditioning, although the geometric warp itself only corrects rotation.

\section{Latency and Throughput Analysis}
\label{sec:suppl-latency-throughput}

\begin{table}[t]
\centering
\footnotesize
\setlength{\tabcolsep}{4.5pt}
\caption{\textbf{Per-stage cost and throughput.}
Steady-state runtime per output latent, averaged over 10 scenes and three
repeats. Each All-GT control uses the same student as its paired method.
FPS counts four RGB frames per latent and excludes VAE decoding.
Our method reduces throughput by 5.6\% for SF and 4.9\% for RF.
Totals are measured directly and may differ from sums of rounded stages.}
\label{tab:latency-stages}
\begin{tabular*}{\columnwidth}{@{\extracolsep{\fill}}lrrrr@{}}
\toprule
& \multicolumn{2}{c}{SF, $K{=}4$}
& \multicolumn{2}{c}{RF, $B{=}1$} \\
\cmidrule(lr){2-3}\cmidrule(lr){4-5}
ms / latent & All GT & Ours & All GT & Ours \\
\midrule
Denoise       & 154.32 & 156.80 & 162.58 & 165.88 \\
Clean KV commit & 38.26 & 38.55 & 145.97 & 145.23 \\
Forecast      & --     & 2.46   & --     & 3.29   \\
Correction    & --     & 5.07   & --     & 4.86   \\
Hints         & --     & 1.52   & --     & 4.61   \\
Other         & 0.80   & 1.06   & 1.57   & 2.41   \\
\midrule
Total         & 193.37 & 205.46 & 310.12 & 326.27 \\
FPS $\uparrow$ & 20.70  & 19.54  & 12.90  & 12.27  \\
\bottomrule
\end{tabular*}
\end{table}

\paragraph{Latency measurement.}
For SF, we report the maximum latency, attained by the first latent of each block, and the mean latency over steady-state latents $z_9$--$z_{20}$. For RF, where latents follow the same generation schedule, we report the mean over $z_8$--$z_{19}$ since they technically have identical latency. For \textit{uniform arrival} schedule, a separate clock controls camera input arrivals, and each ground-truth pose becomes available only when required by the corresponding inference schedule. To account for scene variation, we first average the three runs of each scene, then compute 95\% confidence intervals using a $t$-distribution with nine degrees of freedom. Latency speedups are calculated as ratios of mean latencies, with confidence intervals estimated using paired bootstrap resampling over scenes.

\subsection{Camera Arrival Schedules}

We evaluate two camera arrival schedules to account for their effects on input-to-latent latency.

Under the \emph{compact schedule}, we assume no idle waiting and approximately uniform camera arrivals. For RF, cameras arrive exactly when first needed, and we time the measured runs accordingly. For SF, we schedule computation back-to-back and space four camera arrivals approximately uniformly within each block, subject to first-use constraints. We estimate latency adjustments from one profiled rollout per method and apply them to the averages across 10 scenes.

\begin{figure*}[t]
\centering
\includegraphics[width=\linewidth]{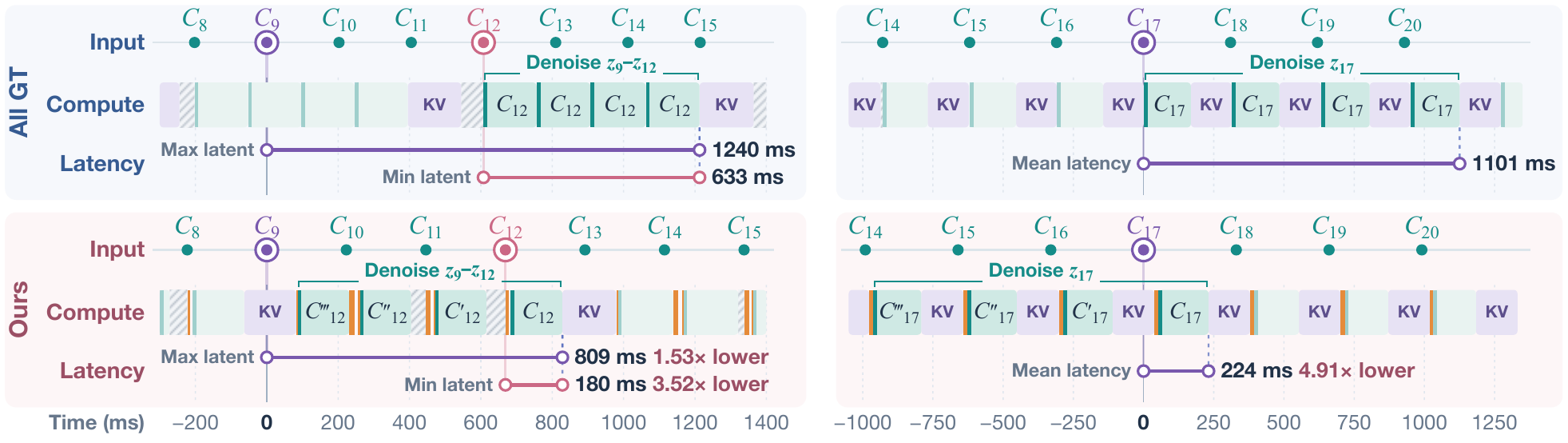}
\caption{\textbf{Measured timelines under uniform camera arrival at matched utilization.}
Left: SF ($K{=}4$); right: RF ($B{=}1$); top: all-GT baseline; bottom: ours.
Cameras $C_i$ arrive at a fixed interval calibrated to each method's sustainable throughput in this separate paced replay (SF: 202 and 210\,ms; RF: 308 and 332\,ms), and the generator waits (hatched) whenever it needs a camera that has not arrived. These intervals therefore differ slightly from the unpaced profile in \cref{tab:latency-stages}.
Highlighted calls denoise the tracked latents ($z_9$--$z_{12}$ for SF, $z_{17}$ for RF) and are labeled with the pose they are conditioned on; primes mark forecast poses, one per camera not yet arrived.
Purple bars are clean KV commits and orange slivers are our forecasting and correction.
Latency runs from a camera's arrival to the end of its latent's final denoising call.
In SF, the all-GT baseline must wait for the last camera of a block, while ours starts on the first camera and corrects as the rest arrive, lowering the maximum latency from 1240 to 809\,ms ($1.53\times$) and the minimum from 633 to 180\,ms ($3.52\times$).
In RF, ours needs $C_i$ only at the final call for $z_i$ instead of three calls earlier, lowering the mean latency from 1101 to 224\,ms ($4.91\times$); because RF uses one camera per step at the arrival rate, its steady-state waits are below 10\,ms and not visible.
Bars show one profiled scene; latency labels are means over 10 scenes $\times$ 3 runs on a single GPU.}
\label{fig:latency-timeline-uniform}
\end{figure*}

Under \emph{uniform arrival}, we replay generation with fixed camera arrival intervals based on each method's sustainable throughput, using slightly conservative estimates: 202 and 210\,ms for baseline and ours in SF, and 308 and 332\,ms in RF, respectively. The generator waits whenever a required camera has not yet arrived, as illustrated in \cref{fig:latency-timeline-uniform}. These intervals are calibrated separately for the replay and may differ slightly from the unpaced throughput measurements in \cref{tab:latency-stages}.

This throughput-matched pacing compares complete systems at matched utilization: the input interval equals the measured time per generated latent, so a higher-throughput system receives inputs more frequently while neither system accumulates a growing input queue. Using one shared interval would instead underutilize the faster system or overload the slower one. As shown in \cref{fig:latency-timeline-uniform}, our method retains substantial latency reductions for both SF and RF under the explicit scheduling waits.

\subsection{Latency Results}

\begin{table}[t]
\centering
\footnotesize
\setlength{\tabcolsep}{3pt}
\begin{tabular}{llccc}
\toprule
& Latency (ms) & All GT & Ours & Reduction \\
\midrule
\multicolumn{5}{l}{\textit{Without camera waits}} \\
SF & Max  & 1207 {\scriptsize[1206, 1209]} & 730 {\scriptsize[724, 737]} & $1.65\times$ {\scriptsize[1.64, 1.66]} \\
   & Mean & 920 {\scriptsize[919, 921]}    & 452 {\scriptsize[449, 454]} & $2.04\times$ {\scriptsize[2.03, 2.04]} \\
RF & Mean & 1089 {\scriptsize[1083, 1095]} & 181 {\scriptsize[180, 182]} & $6.01\times$ {\scriptsize[5.97, 6.05]} \\
\midrule
\multicolumn{5}{l}{\textit{Uniform arrival}} \\
SF & Max  & 1240 {\scriptsize[1239, 1242]} & 809 {\scriptsize[802, 816]} & $1.53\times$ {\scriptsize[1.52, 1.54]} \\
   & Mean & 937 {\scriptsize[936, 938]}    & 495 {\scriptsize[492, 497]} & $1.89\times$ {\scriptsize[1.89, 1.90]} \\
RF & Mean & 1101 {\scriptsize[1095, 1106]} & 224 {\scriptsize[203, 246]} & $4.91\times$ {\scriptsize[4.48, 5.43]} \\
\bottomrule
\end{tabular}
\caption{\textbf{Camera-to-latent latency.}
SF uses $K{=}4$ and RF uses $B{=}1$.
Means over 10 scenes $\times$ 3 runs on a signle GPU, with 95\% confidence intervals over scenes in brackets.
SF values without camera waits are estimates from packing the measured compute.}
\label{tab:latency-ci}
\end{table}

\paragraph{Per-stage cost.}
\Cref{tab:latency-stages} reports steady-state runtime over 10 scenes and three repeats, with each baseline using the same student as its paired method. For SF ($K{=}4$), forecasting, correction, and hint construction take 2.46, 5.07, and 1.52\,ms per latent, respectively. Total runtime rises from 193.37 to 205.46\,ms per latent, reducing throughput from 20.70 to 19.54 RGB FPS (5.6\%). For RF ($B{=}1$), the corresponding costs are 3.29, 4.86, and 4.61\,ms; total runtime rises from 310.12 to 326.27\,ms and throughput falls from 12.90 to 12.27 FPS (4.9\%). FPS excludes VAE decoding.

\paragraph{Camera-to-latent latency.}
\cref{tab:latency-ci} measures latency from a camera's arrival to completion of its latent's final denoising call. With measured compute packed to remove camera waits, our method reduces SF's mean maximum latency from 1207 to 730\,ms ($1.65\times$) and its mean latency from 920 to 452\,ms ($2.04\times$). RF's mean latency falls from 1089 to 181\,ms ($6.01\times$). Under uniformly spaced camera arrivals, including any resulting camera waits, the reductions remain: 1240 to 809\,ms ($1.53\times$) for SF maximum latency, 937 to 495\,ms ($1.89\times$) for SF mean latency, and 1101 to 224\,ms ($4.91\times$) for RF mean latency. The packed SF values are estimates obtained by rearranging measured compute spans; the uniform-arrival results use a calibrated arrival replay.

\paragraph{Timing mechanism.}
\cref{fig:latency-timeline-uniform} shows the uniform-arrival replay with profiled denoising, correction, forecasting, and clean KV commits placed on a common timeline. In all-GT SF, a four-latent block cannot begin until its last camera arrives; our method begins with the first camera and incorporates later cameras through correction during denoising. For the illustrated block, this changes the maximum camera-to-latent latency from 1240 to 809\,ms. In RF, all-GT inference requires a camera before its latent's first denoising call, whereas our method uses its prediction until the final call. For the illustrated steady-state latent, mean latency falls from 1101 to 224\,ms. The bars depict one profiled scene; the latency labels average 10 scenes and three repeats.

\begin{table*}[t]
\centering
\caption{Visual metrics on the common 250-case test set, excluding
the GT anchor. VBench values use the official aggregate.}
\footnotesize
\setlength{\tabcolsep}{2pt}
\newcommand{\vqci}[3]{\shortstack{#1\\[-1pt]{\tiny[#2,#3]}}}
\resizebox{\textwidth}{!}{%
\begin{tabular}{lcccccccccc}
\toprule
& \multicolumn{2}{c}{CLIP~\cite{radford2021learning} $\uparrow$}
& \multicolumn{2}{c}{Distribution $\downarrow$}
& \multicolumn{6}{c}{VBench~\cite{huang2024vbench} $\uparrow$} \\
\cmidrule(lr){2-3}\cmidrule(lr){4-5}\cmidrule(lr){6-11}
\multirow{2}{*}{Method}
& \multirow{2}{*}{CLIP-T}
& \multirow{2}{*}{CLIP-F}
& \multirow{2}{*}{FID~\cite{fid}}
& \multirow{2}{*}{FVD~\cite{unterthiner2019accurategenerativemodelsvideo}}
& Aesthetic & Imaging & Temporal & Motion & Subject & Background \\
& & & & &
Quality & Quality & Flickering & Smoothness & Consistency & Consistency \\
\midrule
SF-K4 baseline, GT camera
& 27.022 & 97.637 & 25.185 & 226.493
& 0.5144 & 0.6783 & 0.9379 & 0.9714 & 0.8303 & 0.9028 \\
\midrule
SF-K4 baseline, late camera
& 27.151 & 97.842 & 25.238 & 244.800
& 0.5184 & 0.6876 & 0.9425 & 0.9739 & 0.8419 & 0.9058 \\
SF-K4 baseline, late + our warp
& 27.002 & 97.762 & 25.467 & 220.720
& 0.5106 & 0.6659 & 0.9428 & 0.9684 & 0.8373 & 0.9055 \\
ActionSplice 1-3
& 26.252 & 97.237 & 31.319 & 301.162
& 0.5025 & 0.5896 & 0.9555 & 0.9767 & 0.8194 & 0.9012 \\
ActionSplice 2-2
& 26.940 & 97.938 & 26.158 & 236.158
& 0.5190 & 0.6522 & 0.9505 & 0.9768 & 0.8394 & 0.9059 \\
\textbf{Ours SF-K4, late camera}
& 27.483 & 97.711 & 25.204 & 230.282
& 0.5193 & 0.6837 & 0.9393 & 0.9698 & 0.8352 & 0.9030 \\
\bottomrule
\end{tabular}%
}
\label{tab:sf4_visual_actionsplice}
\end{table*}

\begin{table}[t]
\centering
\footnotesize
\caption{ViPE full-GT camera trajectory error on 250 scenes.
Rotation uses all 250 scenes; $n_{\rm trans}$ gives the number
with valid translation estimates. Lower is better.}
\setlength{\tabcolsep}{4pt}
\begin{tabular*}{\columnwidth}{@{\extracolsep{\fill}}lrr@{}}
\toprule
Method & Rotation ($^\circ$) $\downarrow$
       & Translation $\downarrow$ \\
\midrule
SF-K4 baseline, GT camera          & 4.588 & 1.0455  \\
\midrule
SF-K4 baseline, late camera        & 7.202 & 1.2501   \\
SF-K4 baseline, + our warp    & 4.392 & 1.1465  \\
SF-K4, ActionSplice 1-3                   & 9.146 & 1.4079  \\
SF-K4, ActionSplice 2-2                   & 6.131 & 1.2363 \\
\textbf{SF-K4, ours full}    & \best{4.139} & \best{1.0601}  \\
\bottomrule
\end{tabular*}
\label{tab:sf4_camera_actionsplice}
\end{table}

\section{Comparison with ActionSplice}
\label{sec:actionsplice_sf4}

ActionSplice~\cite{taghavi2026actionsplice} uses a learned corrector to update the intermediate denoising state when the requested control changes, allowing generation to continue without restarting. We adapt its temporal variant, $\mathrm{CST}_{T}$, to handle late camera arrivals. We train a separate corrector on SolarWM while keeping the released generator and our learned camera forecaster frozen. This allows us to compare correction methods using the same backbone and test scenes.

\paragraph{Baseline variants.}
We evaluate two variants with different camera-arrival schedules. \textit{ActionSplice 1--3} follows our SF-K4 setting: generation starts with one observed pose and three predicted poses, with a new ground-truth pose arriving after each of the first three denoising calls. CST-T progressively corrects suffixes of three, two, and one latent positions. To train a general corrector across different update stages, we use 101{,}940 training captures and 768 held-out captures across six receipt--boundary combinations. Inference uses $(r,m)=(1,1),(2,2),(3,3)$, where $r$ denotes the completed denoising call and $m$ the first editable latent position. This configuration differs from the original ActionSplice setting and is adapted to match our camera schedule.

\textit{ActionSplice 2--2} closely follows the original ActionSplice configuration. It starts with two observed poses and two predictions. The remaining two ground-truth poses arrive together after the second denoising call, requiring a single correction at $(r,m)=(2,2)$. We train a separate corrector on 20{,}000 captures, with 128 validation captures.

Both variants are evaluated on the same 250 test scenes. ActionSplice 1--3 matches our SF-K4 camera-arrival schedule and latency ($4T$), but must correct three future poses using only one observed pose. In contrast, ActionSplice 2--2 is closer to the original ActionSplice setting, using two observed poses and a shorter prediction horizon. However, it achieves a smaller latency reduction, from $7T$ to $5T$, compared with $4T$ for our SF-K4 and ActionSplice 1--3.

\paragraph{Creating training data.}
For each camera update, we run two branches with identical generated history, prompt, initial latent noise, and transition noise. The source branch runs to denoising call $r$ using the cameras available before the update, while the counterfactual branch reaches the same call using the updated cameras. We record their solver states, clean predictions, camera poses, noise trace, update step, temporal boundary, and source-family identity. The corrector learns to predict the residual between the two states. We apply a hard edit mask that allows corrections only in the temporal suffix where camera poses have changed, keeping all other latents unchanged. Training captures are generated from the SolarWM training set, split by source family. Held-out evaluation scenes are excluded from both training and checkpoint selection.

\paragraph{Training and verification.}
We retain the ActionSplice CST-T architecture and its masked, normalized state-matching loss, while adapting the data loader, edit mask, and latent interface to SolarWM. We train the corrector from scratch with batch size 8, AdamW, EMA decay $0.999$, and a fixed learning rate of $10^{-5}$, targeting 200{,}000 optimizer steps. Gradients do not pass through the stored captures, frozen generator, or camera forecaster.

\begin{figure*}[h]
    \centering
    \includegraphics[width=\linewidth]{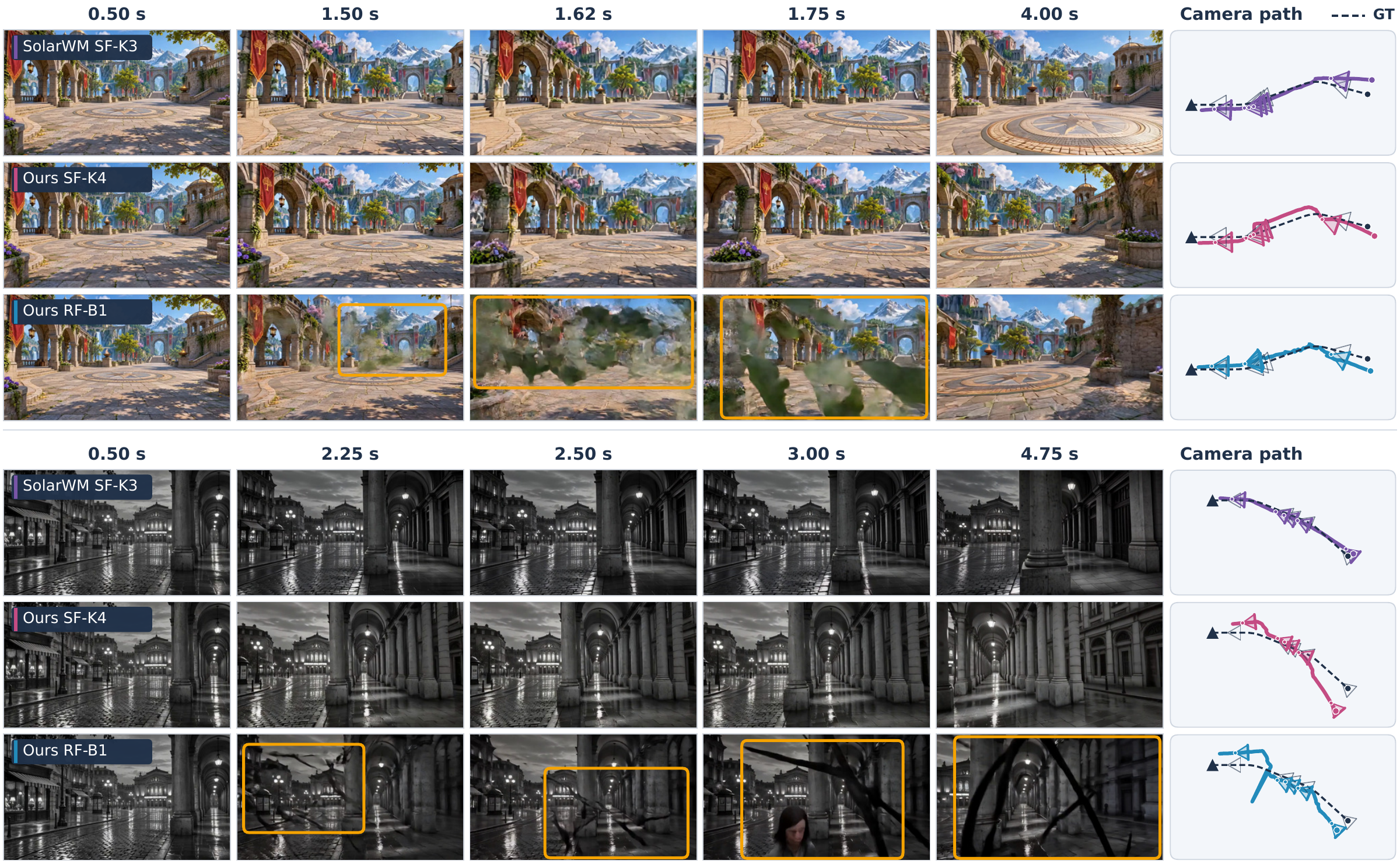}
\caption{\textbf{Foreground Artifacts.} In cartoon- or game-style scenes, our RF-B1 variant may introduce spurious foreground foliage.}
\label{fig:foreground-artifacts}
\end{figure*}

\paragraph{Quantitative results.}
On the common 250-case test set (\cref{tab:sf4_visual_actionsplice}), our SF-K4 late-camera method achieves the highest CLIP-T score (27.483) and an FID of 25.204, close to the GT-camera baseline (25.185). Its FVD is 230.282, compared with 236.158 for ActionSplice 2--2 and 301.162 for ActionSplice 1--3; the late-camera baseline with an emulator attains a lower FVD of 220.720. The VBench dimensions are mixed rather than uniformly improved: our aesthetic-quality score is 0.5193, while ActionSplice 2--2 has the highest motion smoothness (0.9768).

The camera estimates in \cref{tab:sf4_camera_actionsplice} show the clearest advantage. Our method has the lowest ViPE rotation error, $4.139^\circ$, versus $7.202^\circ$ for the uncorrected late-camera baseline, $6.131^\circ$ for ActionSplice 2--2, and $9.146^\circ$ for ActionSplice 1--3. Its translation error is 1.0601, close to the GT-camera baseline's 1.0455 and below both ActionSplice variants (1.2363 and 1.4079).

\paragraph{Qualitative results.}
\cref{fig:qualitative-results-c} and \cref{fig:qualitative-results-d} illustrate the same trend in indoor and outdoor scenes. ActionSplice 1--3 often becomes visibly blurred after the camera update and shows substantial trajectory drift. ActionSplice 2--2 retains more scene detail, but its selected rollouts still show camera-path deviations and occasional abrupt changes in framing. Our SF-K4 and RF-B1 rollouts generally preserve recognizable scene structure while following the dashed GT camera paths more closely in these examples. These figures are illustrative; the paired 250-case results above support the aggregate comparison.

\section{More Qualitative Results}

\begin{figure*}
    \centering
    \includegraphics[width=\linewidth]{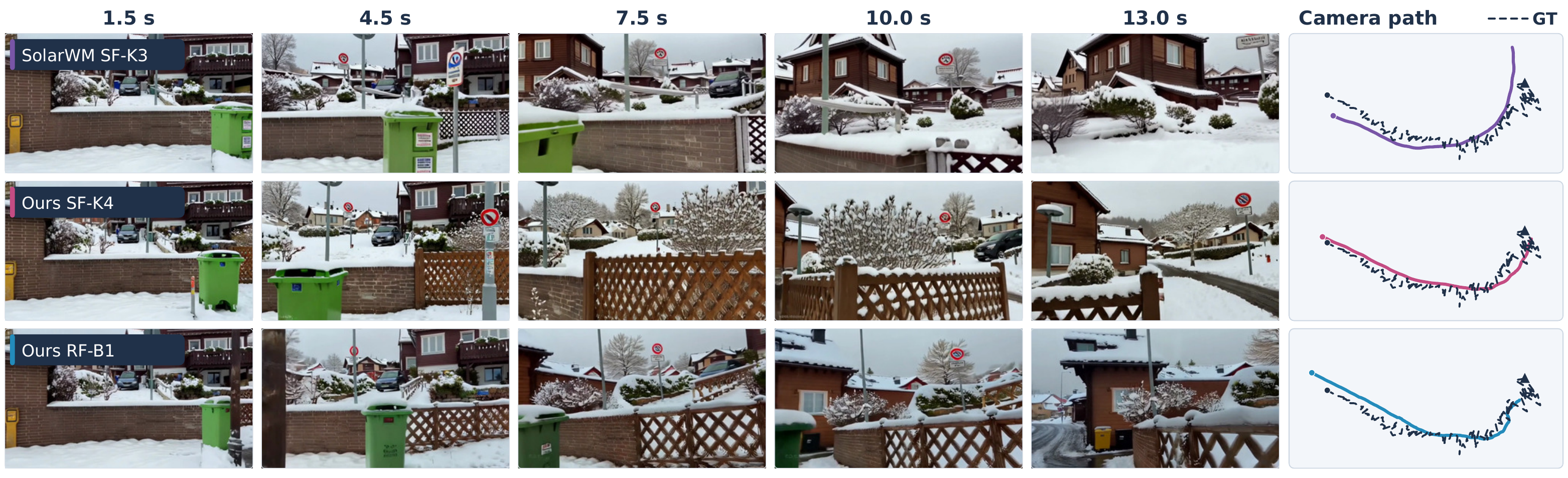}
    \includegraphics[width=\linewidth]{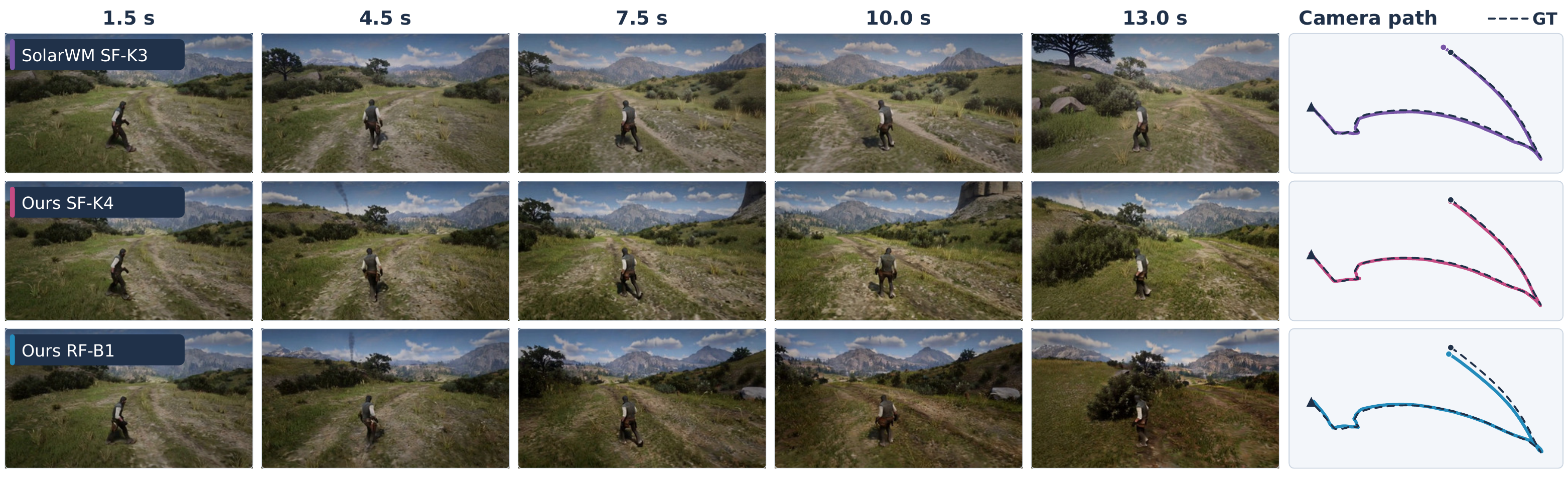}
    \includegraphics[width=\linewidth]{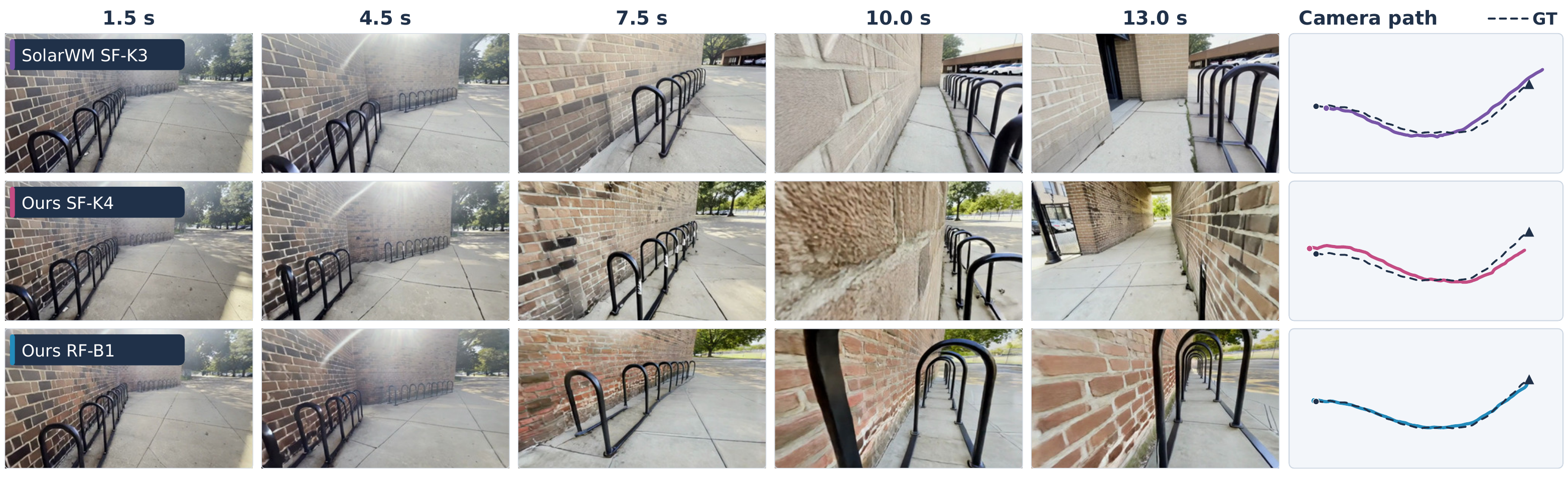}
    \includegraphics[width=\linewidth]{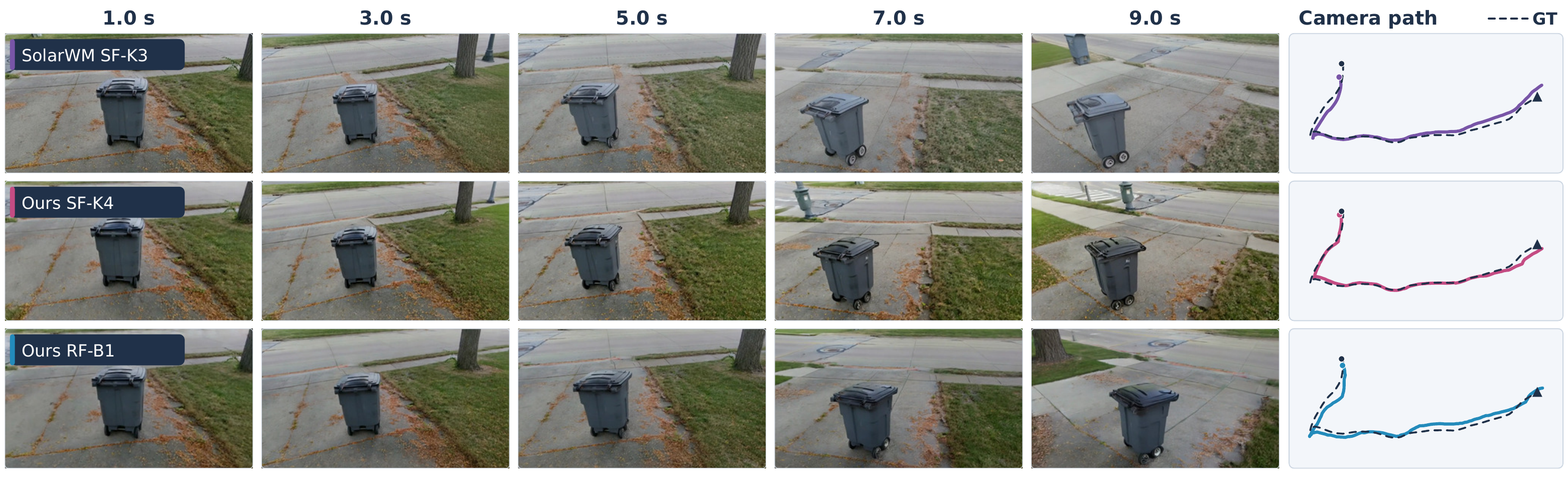}
   \caption{\textbf{Qualitative results (A).} Comparison of the frozen SolarWM SF-K3 baseline with our full method using SF-K4 and RF-B1.}
    \label{fig:qualitative-results-a}
\end{figure*}

\begin{figure*}
    \centering
    \includegraphics[width=\linewidth]{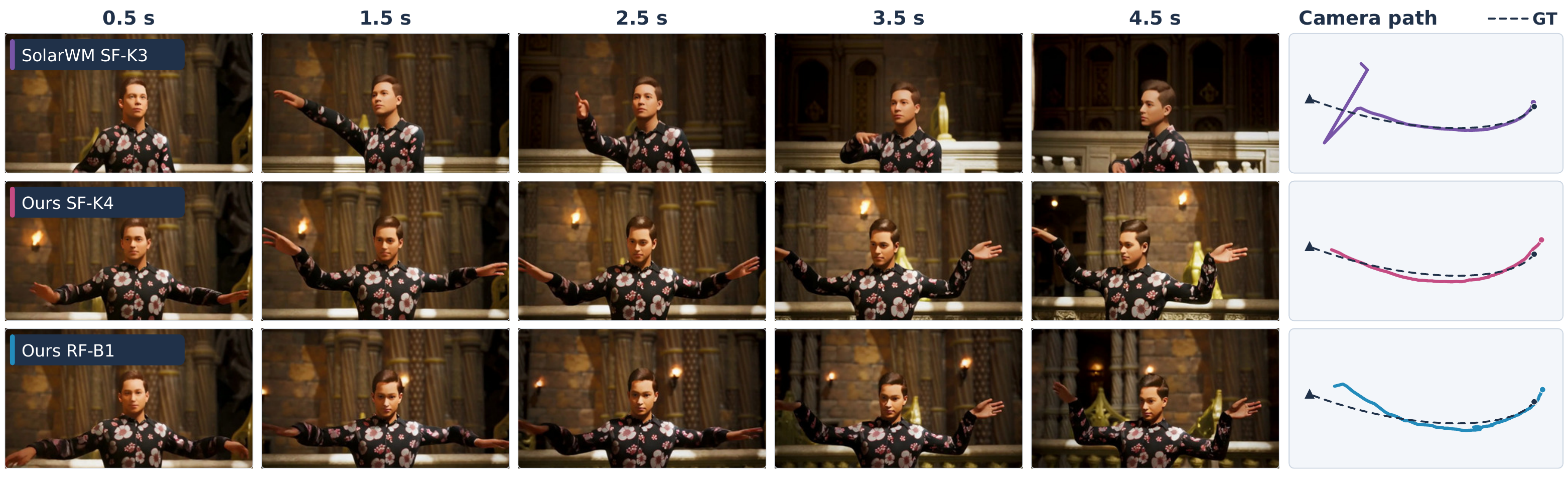}
    \includegraphics[width=\linewidth]{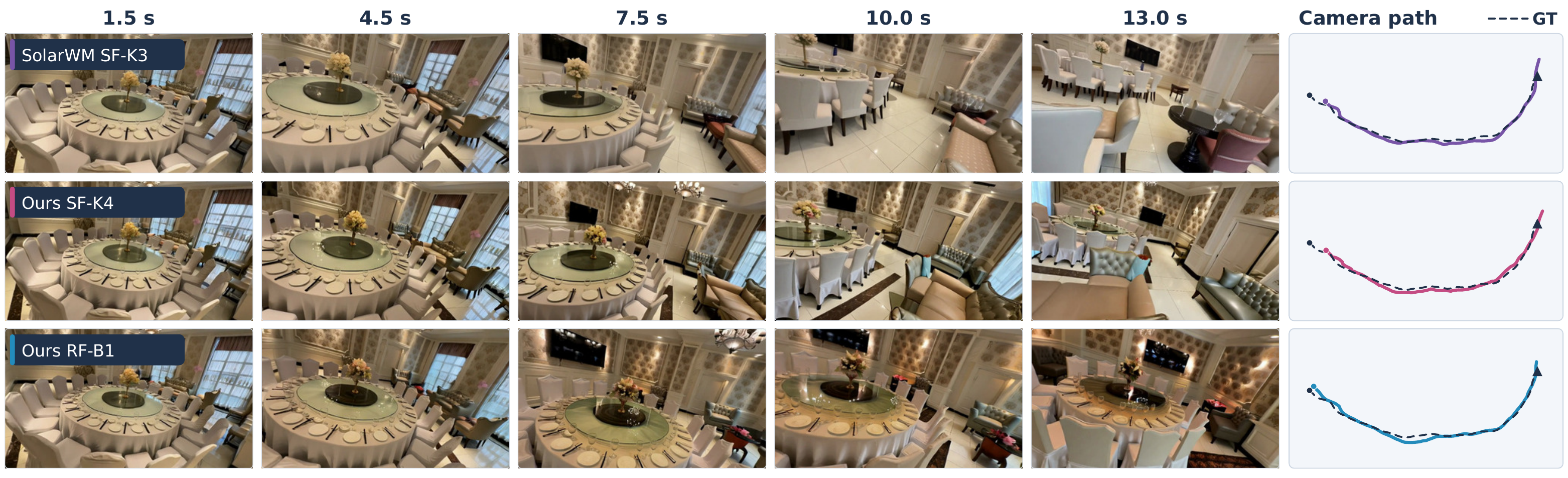}
    \includegraphics[width=\linewidth]{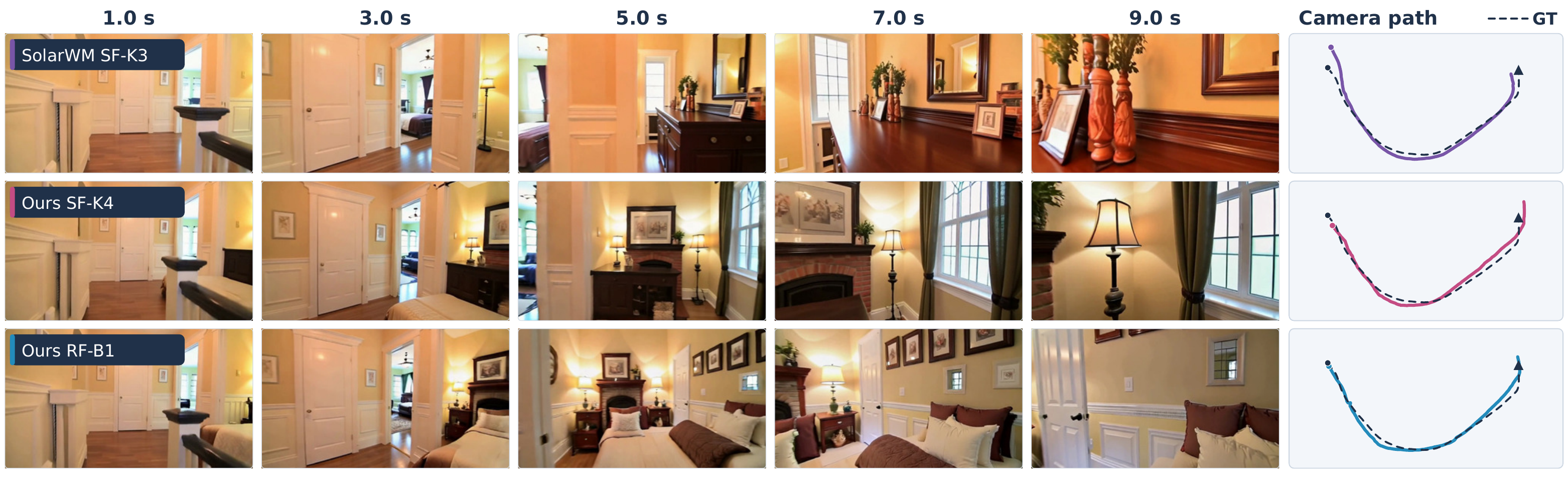}
    \includegraphics[width=\linewidth]{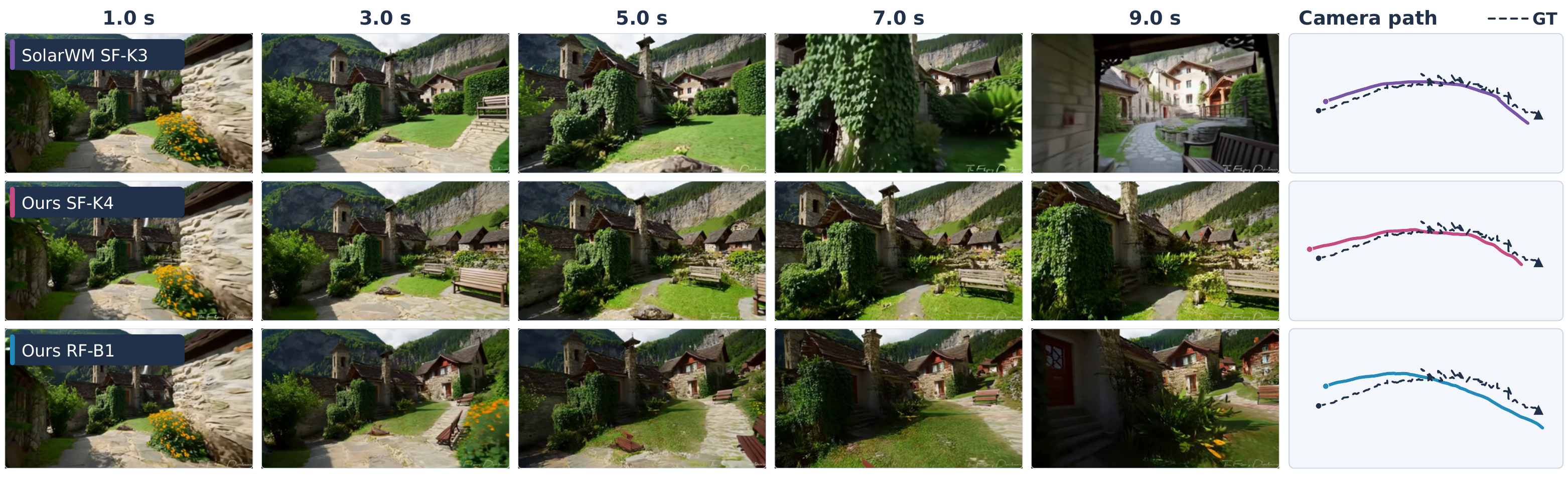}
   \caption{\textbf{Qualitative results (B).} Comparison of the frozen SolarWM SF-K3 baseline with our full method using SF-K4 and RF-B1.}
\label{fig:qualitative-results-b}
\end{figure*}

\begin{figure*}
    \centering
    \includegraphics[width=\linewidth]{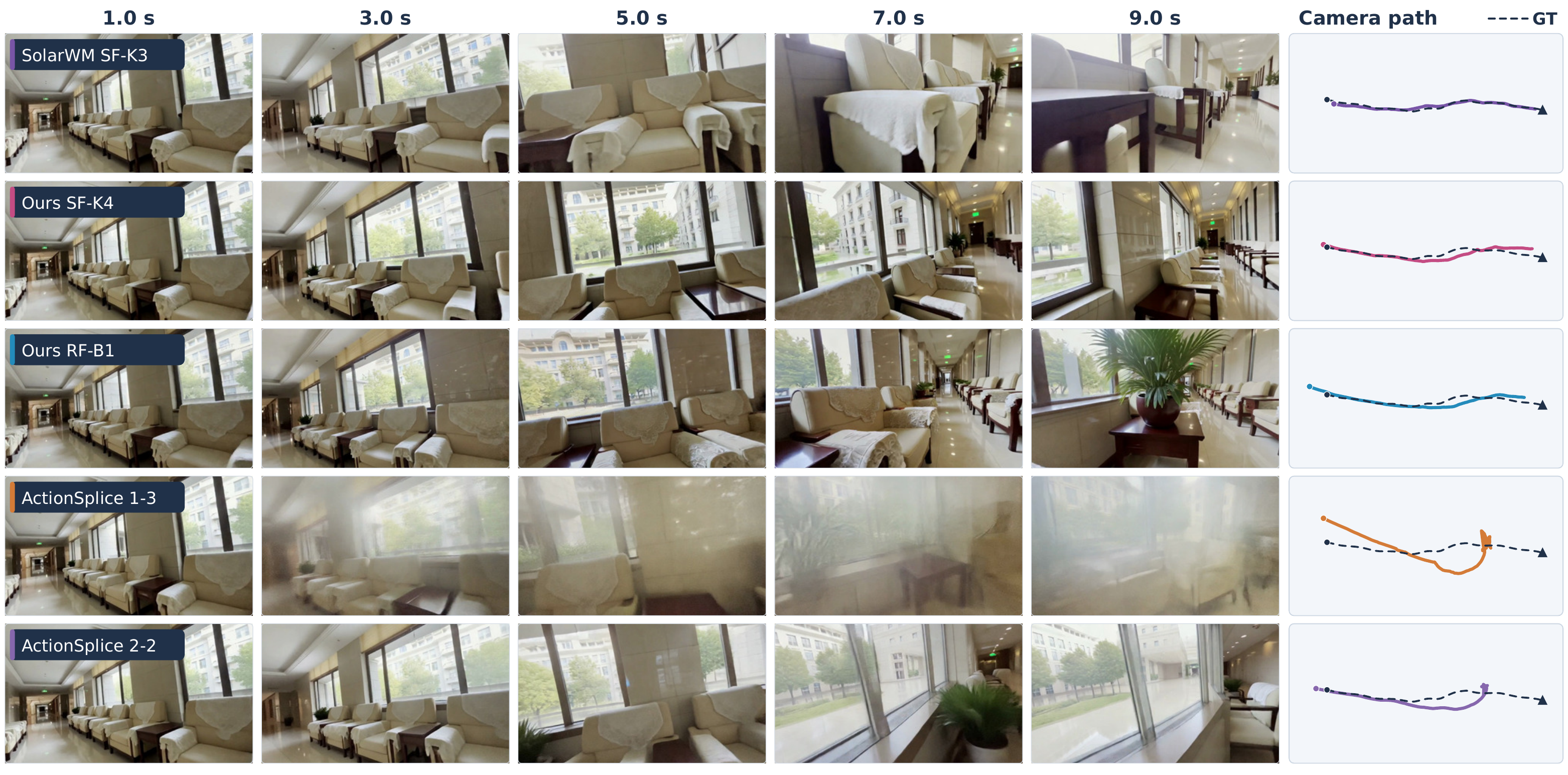}
    \includegraphics[width=\linewidth]{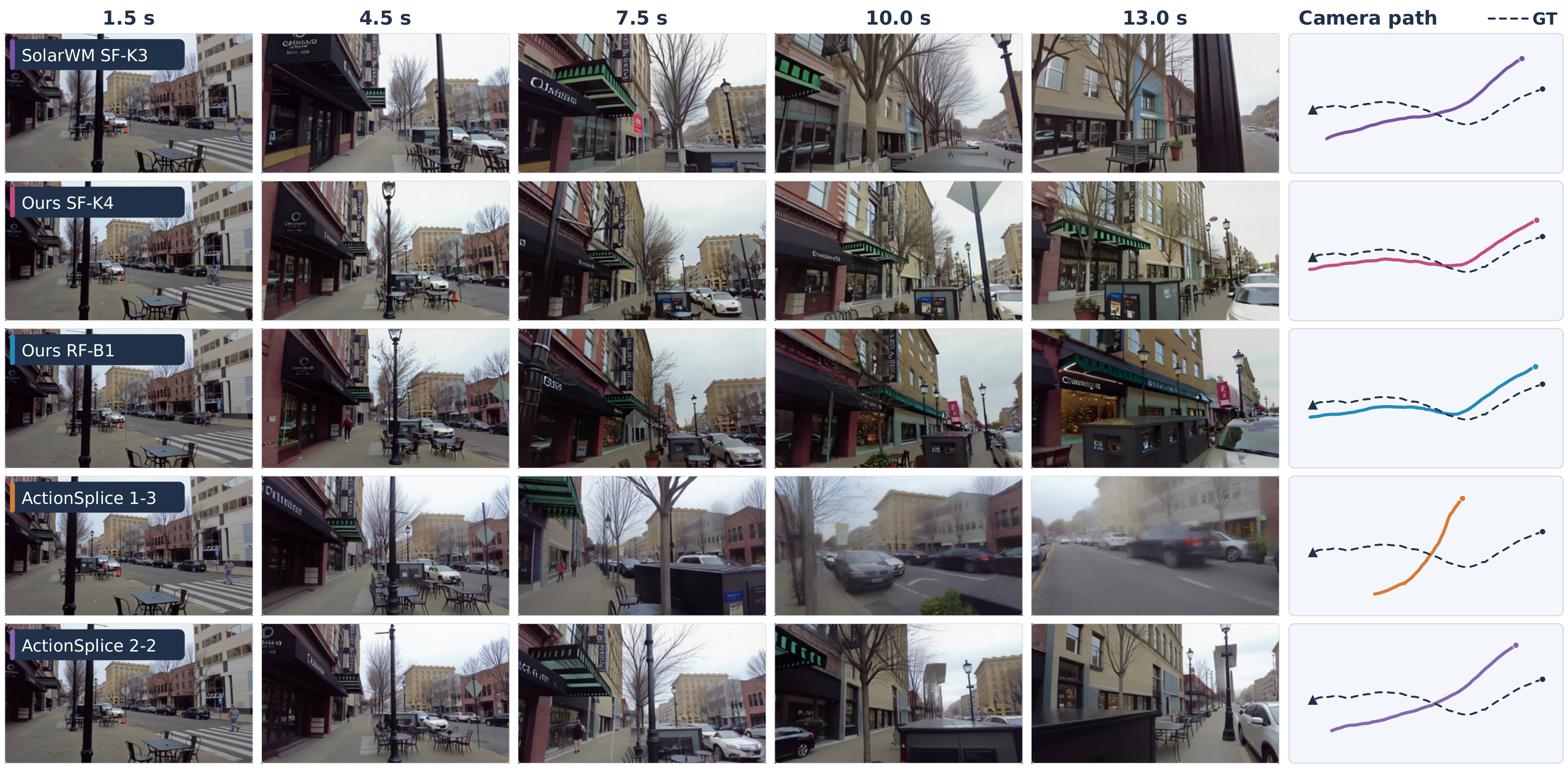}
    \caption{\textbf{Qualitative results (C).} Comparison of the frozen SolarWM SF-K3 baseline, our full method using SF-K4 and RF-B1, and two ActionSplice variants 1-3 and 2-2.}    \label{fig:qualitative-results-c}
\end{figure*}

\begin{figure*}
    \centering
    \includegraphics[width=\linewidth]{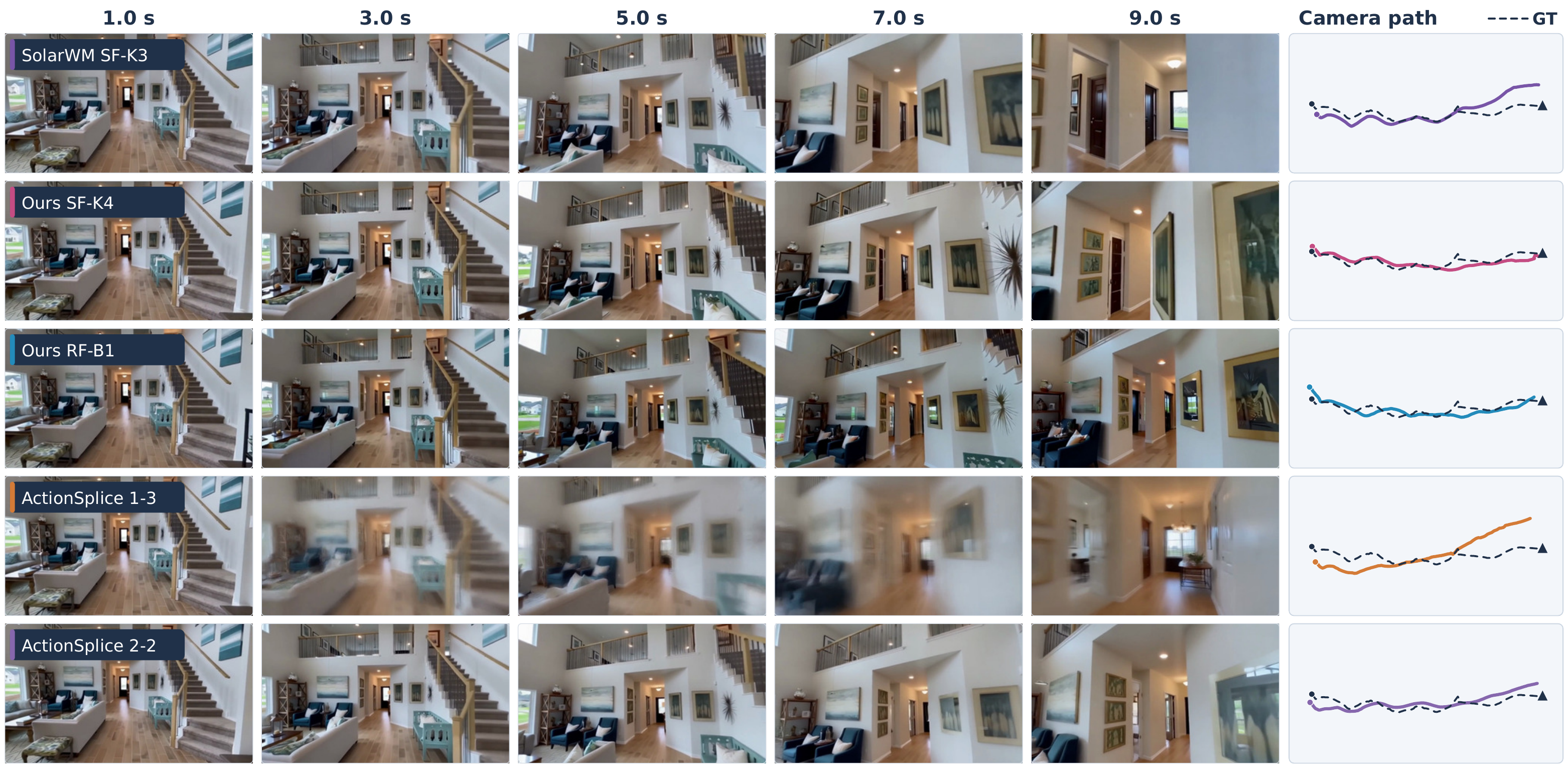}
    \includegraphics[width=\linewidth]{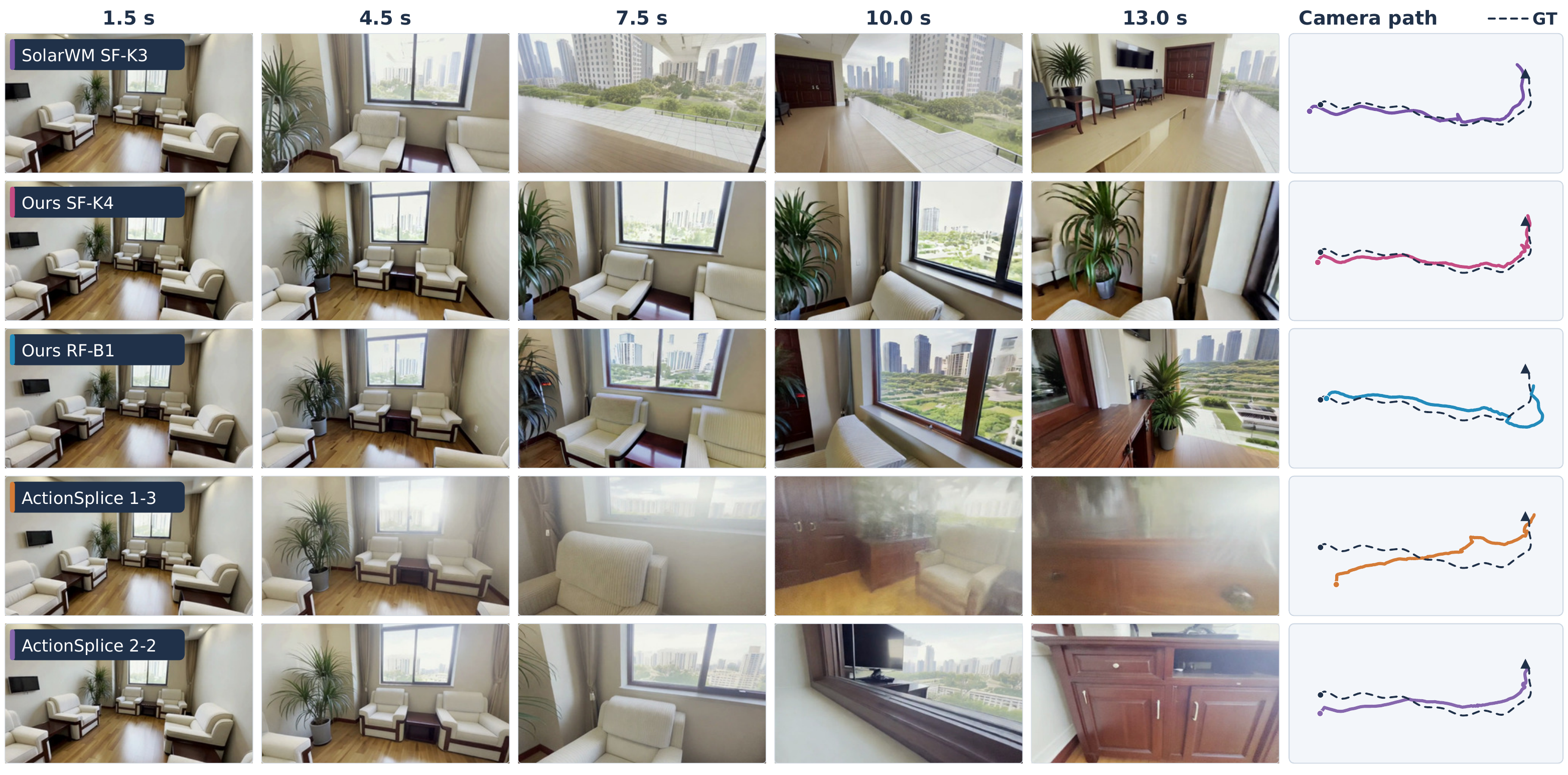}
    \caption{\textbf{Qualitative results (D).} Comparison of the frozen SolarWM SF-K3 baseline, our full method using SF-K4 and RF-B1, and two ActionSplice variants 1-3 and 2-2.}    \label{fig:qualitative-results-d}
\end{figure*}

\begin{figure*}
    \centering
    \includegraphics[width=\linewidth]{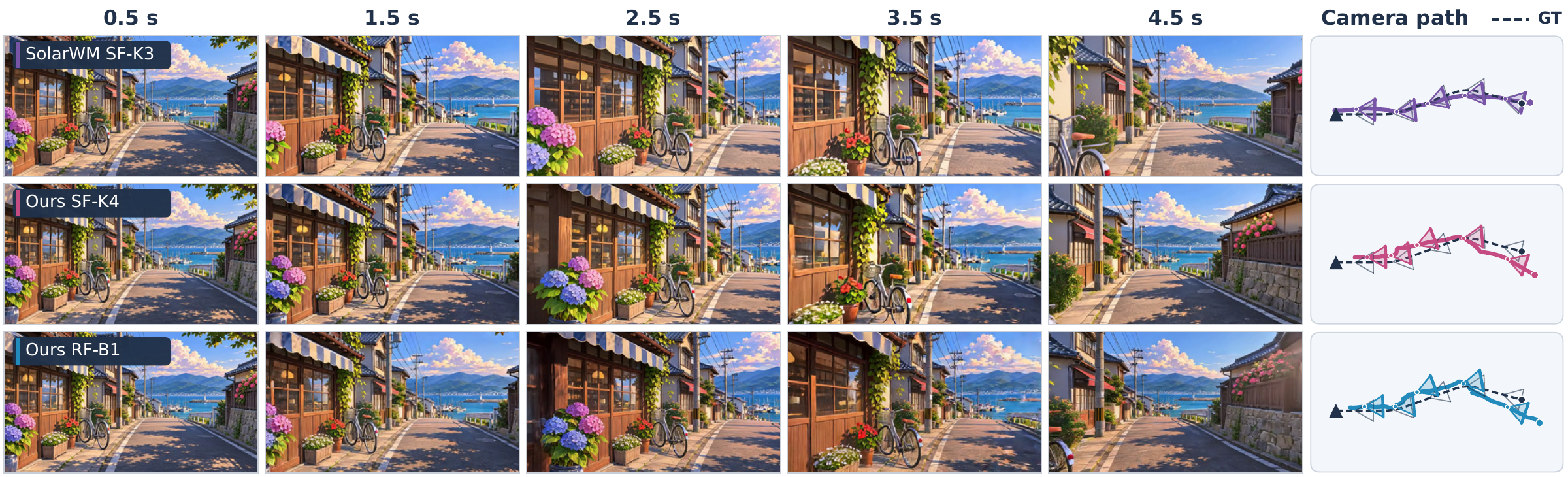}
    \includegraphics[width=\linewidth]{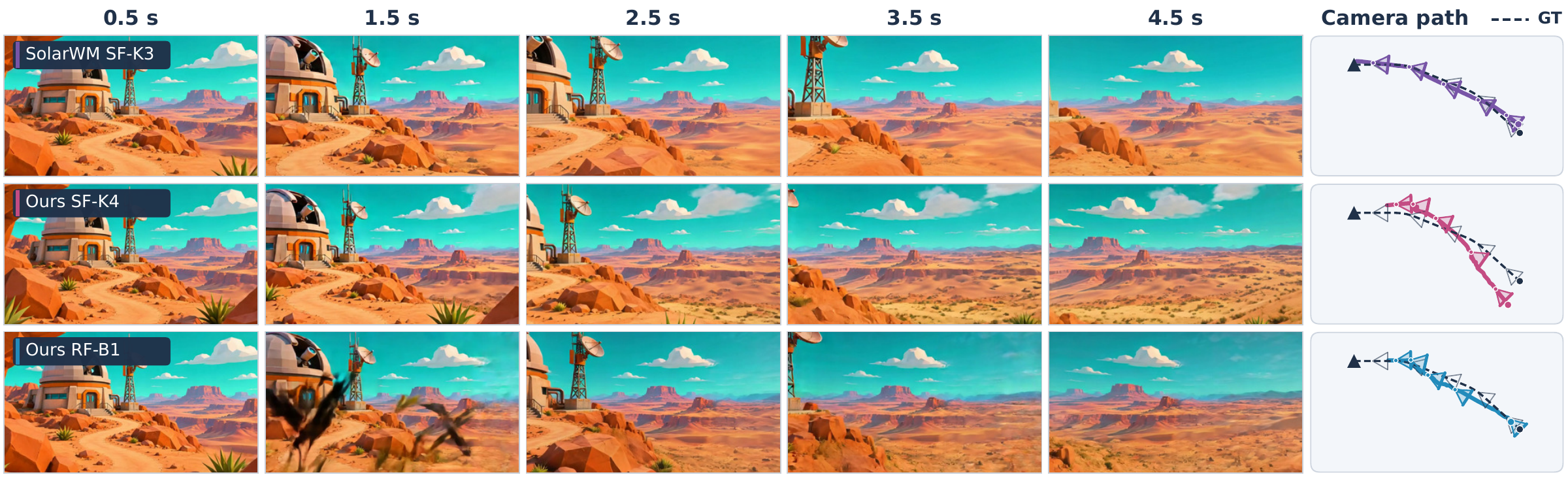}
    \includegraphics[width=\linewidth]{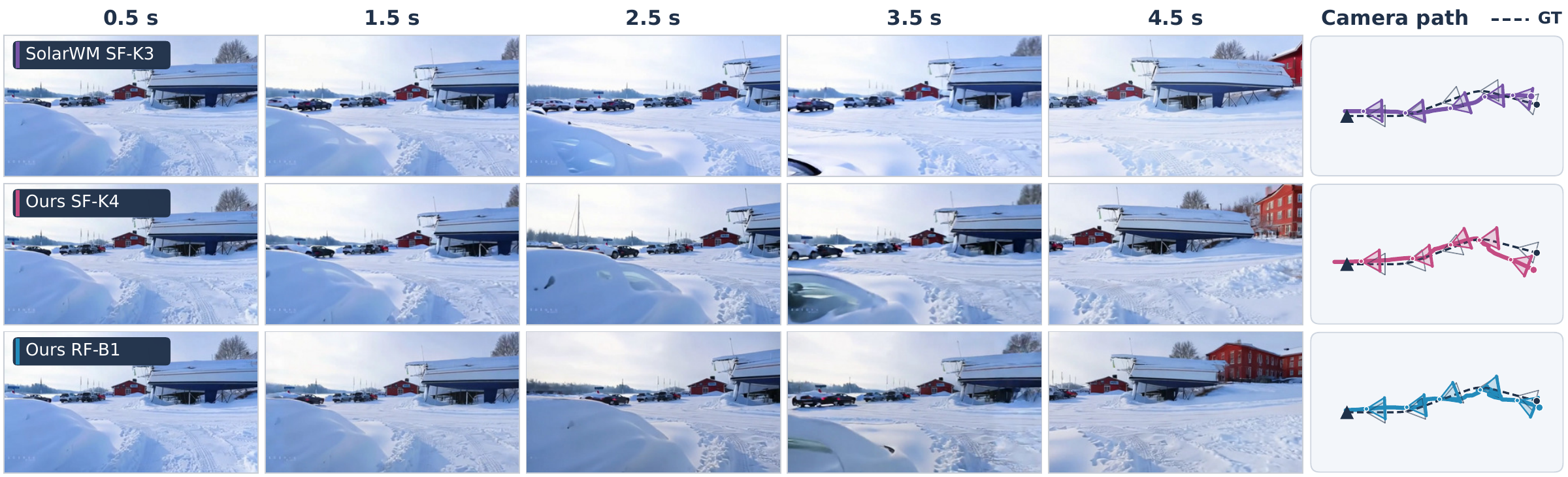}
    \includegraphics[width=\linewidth]{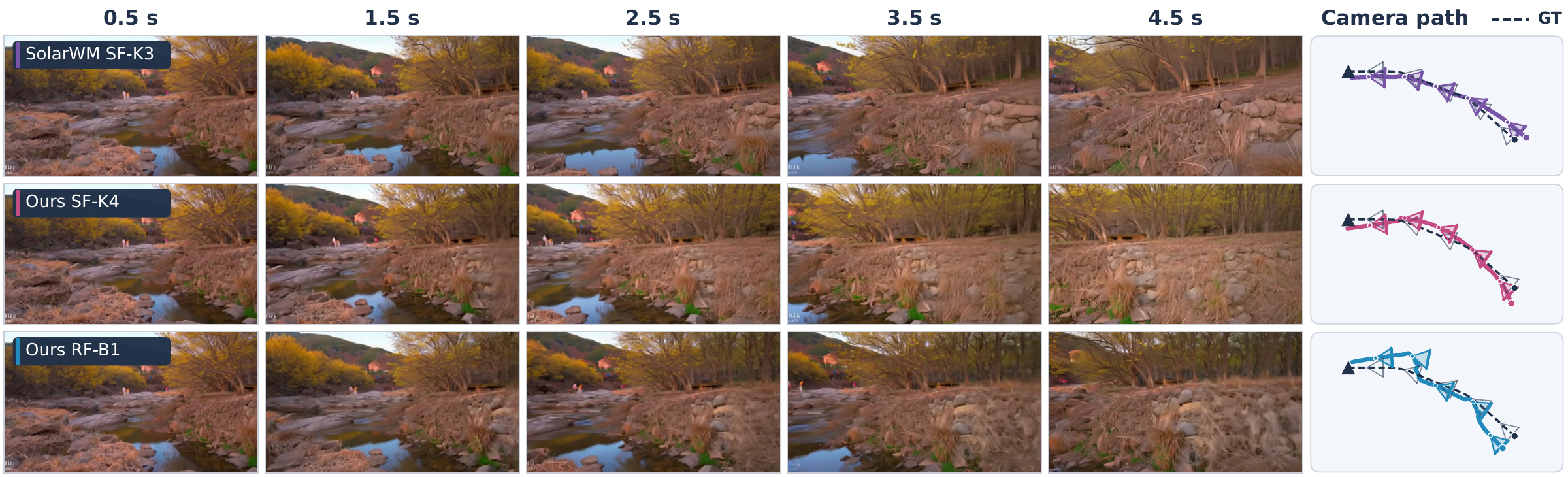}
    \caption{\textbf{Qualitative results (E).} Comparison of the frozen SolarWM SF-K3 baseline, our full method using SF-K4 and RF-B1, on Out of Distribution examples.}    \label{fig:qualitative-results-e}
\end{figure*}

We provide additional qualitative results on the following pages. \cref{fig:qualitative-results-a,fig:qualitative-results-b} compare our methods with SolarWM SF-K3 on more test cases, while \cref{fig:qualitative-results-c,fig:qualitative-results-d} include additional comparisons with ActionSplice. Finally, \cref{fig:qualitative-results-e} evaluates our methods on out-of-distribution cases, including two animation-style initial frames and two cases from the ActionSplice test set.

\cref{fig:foreground-artifacts} illustrates another artifact observed in practice. When large camera corrections are required, our RF-B1 variant may introduce spurious foreground foliage that occludes parts of the scene, particularly in cartoon- or game-style cases. We hypothesize that this is a shortcut learned from game training data to hide visual artifacts caused by large corrections.

\end{document}